\documentclass{article}

\usepackage[main, final]{prefab}

\usepackage[utf8]{inputenc} 
\usepackage[T1]{fontenc}    
\usepackage{hyperref}       
\usepackage{url}            
\usepackage{booktabs}       
\usepackage{amsfonts}       
\usepackage{nicefrac}       
\usepackage{microtype}      
\usepackage{xcolor}         

\usepackage{amsmath}
\usepackage{xcolor}

\usepackage{graphicx}
\usepackage{subcaption}
\usepackage{wrapfig}
\usepackage{multirow}

\title{On Relational Contact Grounding for Visual Robotic Manipulation from Play}

\author{
  Adam T.~Müller$^{1,2}$ \qquad
  Nicolaj C.~Stache$^{1}$ \qquad
  Robby T.~Tan$^{2}$ \\[0.5em]
  $^{1}$Center for Machine Learning, Heilbronn University \\
  $^{2}$National University of Singapore \\[0.4em]
  \texttt{\{adam-theo.mueller, nicolaj.stache\}@hs-heilbronn.de} \\ \texttt{robby.tan@nus.edu.sg}
}

\begin{document}

\maketitle

\begin{abstract}
  Generative models for robotic manipulation trained on unstructured play still struggle to execute precise physical interactions involving multiple objects. Prior work improves trajectory generation by scaling neural architectures, tuning chunk execution, or extracting robot waypoints, yet rarely isolates which modeling choice drives multi-stage success. In this paper, our main goal is to investigate the extent to which different factors affect manipulation performance. For this purpose, we develop a controlled experimental framework that extracts 3D contact locations from passive play using forward kinematics, learns to predict these locations from monocular images, and can explicitly constrain generated trajectories to the predicted contacts. Our experiments reveal that the advantage of expressive generative models over substantially simpler trajectory predictors diminishes when both start and end contact locations are explicitly constrained. On OGBench Cube rearrangement, combining contact grounding with explicit object ordering achieves 84.0\% to 88.0\% post-robot-withdrawal success, more than doubling matched flat and neural waypoint baselines (38.0\% to 40.7\%). On articulated OGBench Scene evaluations, the same interface reaches 75.3\% to 84.0\% success given oracle anchors, yaw, and order (0.0\% for rigid templates). Our audits further expose hovering-without-release failures in flat policies, noise resilience from proprioceptive tracking, and limits in camera-shift sensitivity and three-cube stacking. These findings suggest that future generative models should embed contact geometry structurally, rather than only as auxiliary features, to improve precision while retaining generality.
\end{abstract}

\section{Introduction}\label{sec:Intro}

Learning robotic manipulation from unstructured play offers a promising path toward acquiring diverse skills without task-specific demonstrations or manual rewards~\citep{lynch_learning_2020,gupta_relay_2019}. While expressive sequence models such as Diffusion Policy~\citep{chi_diffusion_2025} and Action Chunking with Transformers (ACT)~\citep{zhao_learning_2023} excel on single-stage demonstrations, coordinating multiple objects over extended horizons from uncurated play remains difficult~\citep{park_ogbench_2025}. Prior work addresses long horizons through temporal abstractions like action chunking and waypoints~\citep{zhang_action_2026,shi_waypoint-based_2023,belkhale_hydra_2023} or through object-centric representations~\citep{zhu_viola_2023,qi_ec-diffuser_2025}. Yet because existing methods bundle perception, planning, and control together, it remains unclear how spatial object grounding, temporal event alignment, planning structure, and policy network complexity individually contribute to reliable multi-stage manipulation.

\begin{figure}[t]
\centering
\newlength{\subfigheight}
\newlength{\subfigsep}
\setlength{\subfigheight}{3.4cm} 
\setlength{\subfigsep}{0.5em}      

\subcaptionbox{Command-to-contact lag.\label{fig1:a}}{%
  \includegraphics[height=\subfigheight]{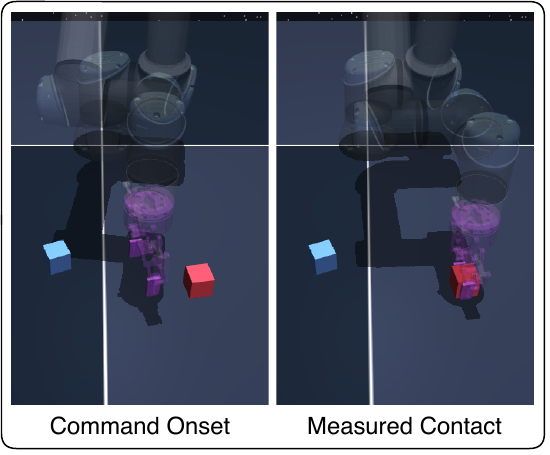}%
}%
\hspace{0.5em} 
\subcaptionbox{Projective ray ambiguity.\label{fig1:b}}{%
  \includegraphics[height=\subfigheight]{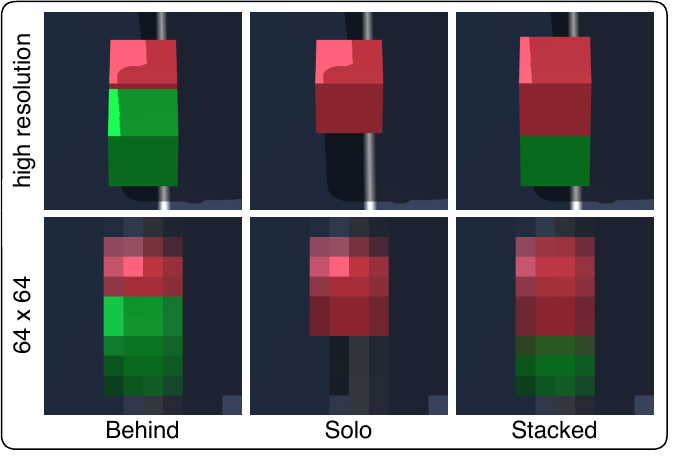}%
}%
\hspace{0.4em}%
\subcaptionbox{Interface vs. Architecture.\label{fig1:c}}[3.65cm]{%
  \includegraphics[height=\subfigheight]{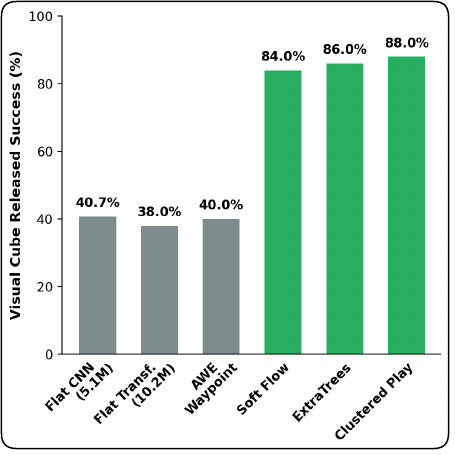}%
}
\caption{\textbf{Physical bottlenecks and empirical attribution.} \textbf{(a)} Gripper close commands precede physical finger arrest, motivating self-supervised 3D contact extraction and alignment. \textbf{(b)} Isolated 2D crops confound 3D depth with stack elevation, requiring relational scene context. \textbf{(c)} Pairing discrete object ordering with 3D-contact-aligned play trajectories more than doubles post-withdrawal success over flat and waypoint baselines.}
\label{fig:1}
\end{figure}

Recent interaction-centric methods condition policies on physical contact locations~\citep{cui_contact-anchored_2026} or object-relative motion segments~\citep{fu_foci_2026}, while other work shows that discrepancies between commanded actions and measured robot states carry useful task information~\citep{li_beyond_2026}. In unsegmented monocular play without depth sensors or ground-truth object poses, three questions remain open. First, can robot proprioception~\citep{bohg_interactive_2017} and relational scene context resolve 3D interaction endpoints from ambiguous 2D images despite small command-to-contact lags (Figure~\ref{fig:1}a--b)? Second, once raw play trajectories are aligned to those contacts, do they remove the need for rigid templates and generalize across objects and articulated mechanisms? Third, how much does that contact alignment matter compared with trajectory model capacity?



To answer these questions, we construct a controlled experimental framework in the form of a modular attribution probe. Like classical Task-and-Motion Planning~\citep{kaelbling_hierarchical_2011,garrett_integrated_2021}, our framework factors manipulation into discrete object interactions. Using monocular play and robot forward kinematics, it learns the self-supervised 3D start and end contact locations of each interaction (contact endpoints) and can anchor play trajectories to them. Comparisons against flat policies and robot-centric waypoints therefore measure the joint effect of 3D contact grounding and discrete ordering. Ablations over contact anchoring inside the same planner, alongside articulated tests with supplied oracle anchors, isolate trajectory grounding directly. We evaluate on OGBench Cube rearrangement, continuous two-cube procedural suites, and OGBench Scene drawers, windows, and buttons (motion execution given oracle anchors, plus a visual probe).

Our experiments yield three main contributions: \textbf{(1)} \textit{Contact anchoring over rigid templates.} Anchoring play trajectories to 3D contacts via soft warping or a contact-relative frame removes hand-crafted primitives and absorbs moderate timing delays. Breaking that anchor degrades every trajectory generator, whereas anchoring both start and end contacts lets classical ExtraTrees and clustered play perform comparably to neural flow matching under a proportional tracker. Paired with discrete ordering, these three reach 84.0\% to 88.0\% post-robot-withdrawal success on continuous OGBench Cube tasks versus 38.0\% to 40.7\% for flat and waypoint baselines (Figure~\ref{fig:1}c). Given oracle contact anchors, yaw, and order, the same motion interface reaches 75.3\% to 84.0\% on articulated OGBench Scene tasks (0.0\% for rigid templates), while learned RGB anchors lower opening success from 16/30 (53.3\%) to 7/30 (23.3\%). \textbf{(2)} \textit{Relational context and simple verification.} Monocular stacking requires multi-entity context, yet a pooled-context MLP achieves similar success to multi-head attention, and self-supervised regression localizes articulated handles offline. Downstream, passive play scoring stays close to active planning, and 2D mask stopping reaches comparable or higher success than learned 3D elevation checks. \textbf{(3)} \textit{Evaluation and sensor audits.} Withdrawal audits separate transient hits from stable placement, exposing hovering without release in flat policies and three-cube stacking limits. Proprioceptive tracking resists photometric shifts and RGB noise while isolating viewpoint fragility to the static-camera readout.

\section{Related Work}

\textbf{Object-Centric and Monocular Pixel Manipulation.} Classical relational rearrangement methods predict object keypoints, dense visual correspondences, or relative SE(3) poses across objects~\citep{florence_dense_2018, zeng_transporter_2021, manuelli_kpam_2022, simeonov_neural_2022, pan_tax-pose_2023, simeonov_shelving_2023}. Recent interaction-centric policies such as FOCI Policy similarly model object-relative motion segments~\citep{fu_foci_2026}. However, these approaches generally rely on calibrated RGB-D sensors, 3D meshes, ground-truth masks, or task-specific demonstrations. A parallel line of work learns entity-centric policies directly from 2D pixels using permutation-equivariant networks, latent particles, or spatial object priors~\citep{yuan_sornet_2021, zhu_viola_2023, haramati_entity-centric_2024, qi_ec-diffuser_2025, haramati_hierarchical_2026-1, daniel_latent_2026, wang_ssi-policy_2026}. Rather than relying on depth hardware, pretrained trackers, or unsupervised latent particles, we follow the principles of Interactive Perception~\citep{bohg_interactive_2017}. We use the robot's own forward kinematics to extract self-supervised 3D contact witnesses from play~\citep{michel_motion-based_2004, florence_robot-supervised_2020, chen_proprioceptive-visual_2026}, enabling relational 3D decoding from uncalibrated monocular RGB.

\textbf{Trajectory Compression, Waypoints, and Contact Interfaces.} Sparse 3D waypoints, keyframes, and hybrid action abstractions shorten control horizons~\citep{james_coarse--fine_2022,shridhar_perceiver-actor_2023,gervet_act3d_2023,shi_waypoint-based_2023,belkhale_hydra_2023}, yet remain robot-centric rather than binding actions to passive objects. Geometric imitation and trajectory-retargeting methods adapt curated demonstrations via non-rigid registration~\citep{schulman_learning_2016}, bottleneck replay~\citep{johns_coarse--fine_2021}, success-filtered pose transforms in MimicGen~\citep{mandlekar_mimicgen_2023}, or RGB-D warping in DITTO~\citep{heppert_ditto_2024}. Parameterized primitive frameworks such as RAPS~\citep{dalal_accelerating_2021}, MAPLE~\citep{nasiriany_augmenting_2022}, and STAP~\citep{agia_stap_2023} pair skills with high-level selection, typically using predefined primitives, online Reinforcement Learning (RL), or known states. Play-based and contact-anchored works learn latent affordances in PLATO~\citep{belkhale_plato_2023}, project gripper-close forward kinematics (FK) for 2D RL affordances in VAPO~\citep{borja-diaz_affordance_2022}, or anchor single-object expert demonstrations via VLMs in CAP~\citep{cui_contact-anchored_2026}, while Visible Touch~\citep{dogan_visible_2026} shows contact conditioning aids multi-grasp control. In contrast, we anchor uncurated monocular play directly to self-supervised multi-object 3D FK contacts without depth, rewards, RL, success filtering, or VLM prompting. Building on imitation attribution~\citep{mandlekar_what_2022,belkhale_data_2023} and command-state lag studies~\citep{li_beyond_2026}, we isolate how contact anchoring affects trajectory generators.

\textbf{Generative Action Chunking and Execution Mechanisms.} Modern visuomotor imitation relies heavily on generative action-sequence models~\citep{chi_diffusion_2025, zhao_learning_2023, lipman_flow_2023}. Recent work shows that naive temporal ensembling can degrade under multimodal demonstrations, motivating guided decoding and variance-adaptive replanning such as RTC~\citep{black_real-time_2026}, Bidirectional Decoding~\citep{liu_bidirectional_2025}, and DVAC~\citep{feng_denoising_2026}. Our controlled adaptations of ACT-style ensembling and DVAC-style chunking on a shared Flow Matching Transformer reveal a stricter geometric limit. Modifying chunk execution rules alone cannot compensate when a flat policy lacks object-bound physical grounding.

\textbf{OGBench Play Benchmarks and Discrete State Abstractions.} On the OGBench play benchmark~\citep{park_ogbench_2025}, flat goal-conditioned imitation and flat offline RL struggle on multi-cube tasks (Appendix~\ref{app:literature_context}). Hierarchical offline RL methods such as HIQL~\citep{park_hiql_2023}, OTA~\citep{ahn_option-aware_2025}, and SAW~\citep{zhou_flattening_2025} improve native first-hit success through temporal-difference (TD) value learning over hindsight sparse rewards, while recent studies show that horizon reduction and decoupled Q-chunking are critical for scaling value learning~\citep{park_horizon_2025, li_decoupled_2026}. On modified OGBench manipulation tasks, WorldDP~\citep{goswami_unifying_2026} combines an object-centric world model with a contact predictor and diffusion policy, showing that removing contact prediction severely harms performance. Rather than unrolling continuous pixel or latent world models step-by-step (Appendices~\ref{app:exploratory_wm} and~\ref{app:literature_context}), we ground discrete contact endpoints from FK and find that simpler generators perform comparably to neural flow matching once both contact endpoints are anchored. Following neuro-symbolic frameworks that link motor skills to symbolic predicates~\citep{konidaris_skills_2018,migimatsu_grounding_2022}, our contact-grounded interface offers a self-supervised state abstraction for structured world models.

\begin{figure}[t]
\centering
  \includegraphics[width=\textwidth]{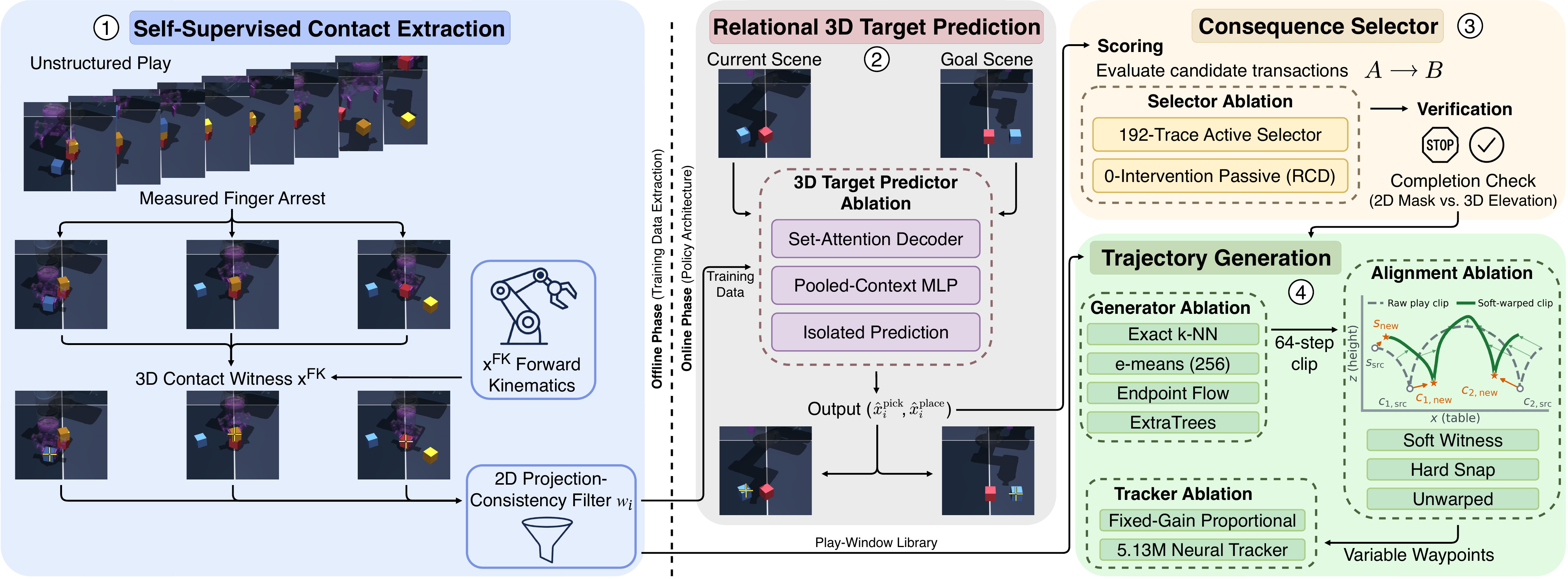}%
\caption{\textbf{The Contact-Grounded Attribution Probe.} Uncurated play is offline-parsed into 3D contact targets and raw motion windows \textbf{(1)}, which supervise a relational 2D-to-3D target predictor \textbf{(2)}. During autonomous inference, a discrete planner selects stable interactions and verifies visual completion \textbf{(3)}, followed by soft witness-warped play-trajectory execution \textbf{(4)}. Dashed boxes mark the controlled ablation axes evaluated in Section~\ref{sec:experiments}.}
\label{fig:2}
\end{figure}

\section{Method}
\label{sec:method}

To study multi-stage manipulation from uncalibrated monocular images without RL or 3D object labels, we build a modular contact-grounded interface as our attribution probe. Rather than inventing a new neural architecture, we combine established components from interactive perception~\citep{bohg_interactive_2017}, equivariant set networks~\citep{zaheer_deep_2017}, and task-parameterized control~\citep{calinon_tutorial_2016}. Separating perception, interaction selection, and trajectory execution lets us swap individual modules while holding the rest of the pipeline fixed (as shown in Figure~\ref{fig:2}).

\textbf{Self-Supervised Contact-Witness Extraction \textit{(Figure~\ref{fig:2}, (1))}.} We extract physical interactions from unannotated play using the robot's gripper encoder and command state. On cube rearrangement, a pick occurs when measured finger closure coincides with object motion, and a release occurs when the gripper opens. On articulated scenes, extraction generalizes to foreground-verified handle slides and closed-finger presses without requiring upward lift (Appendix~\ref{app:foundation_modules}). Analytical forward kinematics (FK) at these events yields raw 3D contact witnesses $x^{\text{FK}} \in \mathbb{R}^3$. As uncurated play can contain mid-air drops and post-release shifts, we weight each witness $i$ by comparing its source-learned 2D projection $\Pi(x_i^{\text{FK}}) \in \mathbb{R}^2$ against the tracked object center $p_{\text{visual}, i} \in \mathbb{R}^2$,

\begin{equation}
\label{eq:proj_residual}
w_i = \mathrm{clip}\!\left(\exp\!\left(-\beta \|\Pi(x_i^{\mathrm{FK}}) - p_{\mathrm{visual}, i}\|_2^2\right),\, w_{\min},\, 1\right),
\end{equation}

where $\beta = 0.125\text{ px}^{-2}$ ($\sigma = 2\text{ px}$) and $w_{\min} = 0.001$ downweight unstable releases without rewards or human labels. To isolate passive objects from $64\times64$ RGB without ground-truth masks or supplied color palettes, we combine static background subtraction with learned motor-conditioned robot self-recognition to filter out OGBench's semi-transparent arm, followed on cubes by source-fitted appearance clustering and Hungarian matching across current and goal frames (Appendix~\ref{app:foundation_modules}). This fixed front-end serves only as a controlled probe for static backgrounds and color-distinct objects, not as a general detector.


\textbf{Relational 3D Target Prediction \textit{(Figure~\ref{fig:2}, (2))}.} In monocular images, projective ray ambiguity prevents an isolated 2D crop from distinguishing an elevated stacked block from one resting farther back on the table. To resolve 3D depth and elevation, our contact-state readout processes all visible entity descriptors $e_i$ together using permutation-equivariant set decoders~\citep{zaheer_deep_2017,lee_set_2019}, comparing multi-head Set-Attention against a parameter-matched Pooled-Context MLP (Appendix~\ref{appsubsec:decoderArchs}) to predict 3D pick and place coordinates $(\hat{x}_i^{\text{pick}}, \hat{x}_i^{\text{place}})$. On articulated scenes, a self-supervised CNN trained on weighted FK witnesses similarly regresses 3D cube, handle, and button endpoints directly from RGB for a fixed five-slot inventory derived from passive FK statistics (Appendix~\ref{app:foundation_modules}).


\textbf{Discrete Consequence Selector and Visual Stopping \textit{(Figure~\ref{fig:2}, (3))}.} On cubes, rather than unrolling a continuous latent world model over hundreds of steps, a 1-step conditional selector scores candidate object-to-goal and clearance moves by predicted pairwise instability, falling back to greedy unresolved-goal selection on three-object tasks. The primary selector trains on passive play plus 192 autonomous neural intervention traces labeled strictly from observed RGB acquisition and post-release stability proxies. We also ablate a passive 0-intervention Refining Compositional Diffusion (RCD)-inspired source-density selector (Appendix~\ref{appsubsec:transOrder_visStop}) and compare 2D mask stopping against a learned 3D elevation check (Section~\ref{sec:baselines}).



\textbf{Contact-Aligned Play Trajectories \textit{(Figure~\ref{fig:2}, (4))}.}
To execute a selected interaction without hand-crafted skill phases, we resample raw passive play windows into uniform sequences of end-effector XYZ positions and continuous finger aperture. Given the current robot start and two inferred 3D contact anchors, a generator proposes a trajectory and aperture curve. Each XYZ sample deforms smoothly toward the start and contact anchors using inverse-distance weights, preserving off-contact gripper closures such as button presses. Thresholding the median-filtered aperture sets gripper transitions, and geometric curve simplification yields variable-length waypoint sequences (all fixed constants shared unchanged across cubes and articulated scenes, see Appendix~\ref{appsubsec:traj_extr_rules}). As this soft witness-warping interface is architecture-agnostic, we evaluate two absolute-coordinate retrieval methods (exact $k$-nearest neighbors and 256-prototype trajectories clustered via e-means~\citep{bessa_e-means_2026}) and two regressors predicting in a first-contact-relative frame (endpoint-prediction flow matching and 128-tree ExtraTrees) on identical inputs. Controlled ablations replace soft warping with rigid start-only translation, execute raw contact-relative regressor outputs without warping or start shifts, add hard snapping at aperture switches, or substitute a rigid six-phase pick-and-place template. A fixed-gain proportional tracker executes these waypoints from proprioception alone, alongside transfer controls with a frozen 5.13M neural tracker (Appendix~\ref{app:foundation_modules}).

\section{Experiments}\label{sec:experiments}

\subsection{Environments, Information Contract, and Evaluation Protocol}\label{sec:exp_protocol}

{\setlength{\parskip}{3pt}
We evaluate on the unmodified OGBench 1.2.1~\citep{park_ogbench_2025} Cube suite (Single, Double, and Triple) and two locked 50-world continuous procedural banks (Bank~A for attribution, Bank~B for confirmation) covering single-cube, placement, swap, and stack tasks. Beyond rigid cubes, we test \texttt{visual-scene-play-v0} via a 150-trial motion-interface study on three visible tasks, an offline RGB localization audit, a 30-world visual \texttt{open} probe, and an occluded-drawer diagnostic (Section~\ref{sec:limitations}). Environment IDs, task names, horizons, and bank splits appear in Appendix~\ref{app:GiveMeAName}.

\textbf{Observation and Supervision Contract.} Every method observes four-frame $64 \times 64$ RGB histories, a goal image, joint encoders, and analytical FK, with no rewards, task IDs, depth, meshes, or simulator object poses. Runtime guards block simulator calls during planning. In the Scene motion-interface study, all generators share identical oracle reset anchors (plus a 25~mm press offset), tool yaw, and operation order without mechanism-state feedback, isolating trajectory execution from perception and planning.

\textbf{Metrics and Statistical Protocol.} Native OGBench ends on the first step all cubes fall within 40~mm of their targets (first-hit). Because sweeps or hovering can trigger this check, we run separate full-budget episodes followed by a 50-command robot withdrawal probe that opens the gripper and retracts upward. \textbf{Ever} counts any 40~mm hit before withdrawal, \textbf{Primary} requires all objects within 40~mm across the final 10 autonomous commands, and \textbf{Released} requires the same across the final 10 probe steps, exposing hovering without release. Cube pairs 50 worlds with three fits ($n=150$) varying readout and path seeds over shared perception, tracker, and selector modules, while Scene pairs one fit across 50 seeds and three tasks ($n=150$). Contrasts use paired world-cluster permutation tests with Holm--Bonferroni correction, and non-significant intervals spanning zero do not establish equivalence (Appendix~\ref{app:GiveMeAName}).
\par}

\subsection{Baselines and Ablation Design} \label{sec:baselines}

{\setlength{\parskip}{3pt}
We compare our contact-grounded interface against flat policies and waypoint baselines trained on the same play corpora (implementation and tuning details in Appendix~\ref{appsec:MechAdapts}).

\textbf{Flat Visuomotor Imitation.} We train Conditional Flow Matching action-chunk policies with a 5.1M CNN and a 10.2M Action Transformer, both receiving the same learned 3D contact-teacher features and an auxiliary distillation loss. To separate 2D entity factorization from 3D contact grounding, we also train a 10.2M 2D Object-Centric Flat Transformer using only frozen Hungarian-matched 2D entity descriptors without 3D teacher inputs or distillation.

\textbf{Execution-Rule Adaptations.} On the locked 10.2M flat Transformer backbone, we evaluate ACT-style exponential temporal ensembling~\citep{zhao_learning_2023} and DVAC-style variance-adaptive replanning~\citep{feng_denoising_2026} as controlled mechanism ablations rather than full reproductions of the original codebases.

\textbf{External Robot-Waypoint Learning.} As a controlled two-level hierarchical Behavior Cloning (BC) baseline, we integrate AWE's official dynamic-programming waypoint code~\citep{shi_waypoint-based_2023}, tuned across 720 development rollouts. We evaluate AWE with a fixed-gain proportional tracker (8~mm, 2 to 4 steps) and our frozen 5.13M neural tracker, without discrete object ordering or completion loops, alongside \texttt{Intervention-Replay} and \texttt{Source-Union} data-exposure controls for AWE and flat policies. These end-to-end cube baselines are omitted on Scene, where oracle anchors isolate motion execution. Our contact-aligned paths reuse the same proportional tracker under the neural tracker's 12~mm, 3 to 12 step schedule.

\textbf{Hierarchy Ablations.} Across three paired fits per method, we ablate readout context and weighting, trajectory alignment, and ordering or stopping following Figure~\ref{fig:2} and Table~\ref{tab:interface_attribution} (details in Appendix~\ref{app:framework_details}), including the passive RCD selector~\citep{lee_refining_2026}. Matched-schedule tracker controls and the fixed-phase $3 \times 2$ timing factorial appear in Appendix~\ref{app:internal_and_exec}.
\par}


\begin{table}[t]
\centering
\caption{End-to-End Baseline Comparison on Procedural and Native Multi-Object Tasks}
\label{tab:baselines}
{
\setlength{\tabcolsep}{3pt}
\begin{tabular}{lcccccc}
\toprule
\textbf{Method} & \multicolumn{3}{c}{\textbf{Procedural Bank B}} & \multicolumn{3}{c}{\textbf{Native OGBench}} \\
\cmidrule(lr){2-4} \cmidrule(lr){5-7}
& \textit{Primary} & \textit{Released} & \textit{Ever} & \textit{Single} & \textit{Double} & \textit{Triple} \\
\midrule
Matched Flat CNN & 20.0\% & 40.7\% & 45.3\% & $\sim$100\% & 60.7\% & 31.3\% \\
Flat Transformer & & & & & & \\
\quad (2D Obj.-Centric, 10.2M) & 22.0\% & 40.7\% & 43.3\% & $\sim$100\% & 58.0\% & 12.0\%$^\dagger$ \\
\quad (3D Teacher, 10.2M) & 21.3\% & 38.0\% & 44.0\% & $\sim$100\% & 60.7\% & 12.0\%$^\dagger$ \\
AWE (Proportional Tracker) & 14.0\% & 20.7\% & 22.7\% & $\sim$100\% & 16.0\% & 12.7\% \\
AWE (Neural Tracker) & 30.7\% & 40.0\% & 44.0\% & $\sim$100\% & 53.3\% & 20.7\% \\
Fixed-Phase Flow (Neural Tracker) & 78.0\% & 79.3\% & 91.3\% & $\sim$100\% & 92.0\% & 74.0\% \\
Soft Play (Exact $k$-NN, Prop. Tracker) & 85.3\% & 86.7\% & \textbf{99.3\%} & $\sim$100\% & \textbf{94.7\%} & \textbf{76.7\%} \\
Clustered Play (e-means, Prop. Tracker) & \textbf{87.3\%} & \textbf{88.0\%} & 97.3\% & $\sim$100\% & 94.0\% & 73.3\% \\
\bottomrule
\multicolumn{7}{p{0.95\linewidth}}{\footnotesize $^\dagger$Zero-shot from Double-Cube. Source-Union Flat (App.\ Table~\ref{tab:fairness}) reaches 39.3\% Triple. Bottom three rows combine discrete ordering with contact-aligned execution (isolated alignment controls in Table~\ref{tab:interface_attribution}).}
\end{tabular}
}
\end{table}


\begin{table}[t]
\centering
\caption{Interface Attribution: Cross-Regime Trajectory Generators and Component Ablations} 
\label{tab:interface_attribution}
\small
\setlength{\tabcolsep}{3pt}
\begin{tabular}{lccc} 
\toprule
Variant (12/3--12 Proportional Tracker) & Cube B (Pri.\ / Rel.) & Cube Stack (Rel.) & Scene Oracle$^\dagger$ (Rel.) \\ 
\midrule
\multicolumn{4}{l}{\textit{Trajectory Generators and Alignment Controls (Set-Attention Readout, Active Selector, 3D Stop on Cube)}} \\
Fixed 6-Phase Keyframes & 85.3\% / 85.3\% & 60.0\% (27/45) & 0.0\% (0/150) \\ 
Start Trans.\ Only (Exact $k$-NN) & 10.7\% / 10.7\% & 4.4\% (2/45) & 3.3\% (5/150) \\ 
Exact $k$-NN + Hard Snap (Clamped) & \textbf{88.0\% / 88.7\%} & 62.2\% (28/45) & 23.3\% (35/150) \\ 
Exact $k$-NN (Soft Warp) & 85.3\% / 86.7\% & 57.8\% (26/45) & 66.0\% (99/150) \\ 
Clustered Play (e-means, $K=256$, Soft) & 87.3\% / 88.0\% & \textbf{66.7\% (30/45)} & 75.3\% (113/150) \\ 
Endpoint Flow (160.6k params, Soft) & 82.7\% / 84.0\% & 60.0\% (27/45) & 82.0\% (123/150) \\ 
ExtraTrees (128 Trees, Soft) & 85.3\% / 86.0\% & \textbf{66.7\% (30/45)} & \textbf{84.0\% (126/150)} \\ 
\midrule
\multicolumn{4}{l}{\textit{Readout, Selector, and Stopping Ablations (Cube Bank B, Exact $k$-NN Soft Warp Anchor)}} \\
Isolated Contact Readout (406k) & 68.0\% / 70.0\% & 11.1\% (5/45) & -- \\ 
Pooled-Context MLP (406k) & 84.7\% / 86.7\% & 57.8\% (26/45) & -- \\ 
Unweighted Readout (without Eq.~\ref{eq:proj_residual}) & 78.0\% / 82.0\% & 57.8\% (26/45) & -- \\ 
Passive 0-Intervention RCD Selector & 82.0\% / 84.0\% & 57.8\% (26/45) & -- \\ 
2D Visual-Only Stopping & \textbf{88.7\% / 90.0\%} & \textbf{66.7\% (30/45)} & -- \\ 
\bottomrule
\multicolumn{4}{p{0.94\linewidth}}{\footnotesize \textit{Note:} Cube Bank~B pools 3 paired fits $\times$ 50 worlds ($n=150$, 500+50 steps). $^\dagger$Scene evaluates 1 fit $\times$ 50 seeds $\times$ 3 tasks (750+50 steps) with supplied oracle reset anchors (plus 25~mm press offset), yaw, and order (Ever, Primary, and Released coincide). Paired Holm-corrected contrasts, including full start-only and raw-decoded ablations, appear in App.\ Tables~\ref{tab:soft_contrasts} and~\ref{tab:scene_motion}.}
\end{tabular}
\end{table}


\subsection{Results}

Our experiments examine three questions. First, how does our contact-grounded interface compare with flat policies and robot-centric waypoints, and where do those baselines fail? Second, do soft contact alignment, timing, or network capacity drive performance across cubes and articulated tasks? Third, which components inside the hierarchy are necessary, and how does tracking behave under sensor shifts?

\textbf{Contact Grounding vs.\ Flat Policies and Waypoints.} On Procedural Bank~B (Table~\ref{tab:baselines}), Soft Play reaches 85.3\% Primary and 86.7\% Released success, and Clustered Play reaches 87.3\% and 88.0\%. Both more than double matched flat policies (38.0\% to 40.7\% Released) and tuned AWE with the neural tracker (30.7\% Primary, 40.0\% Released), while the fixed-phase neural anchor already reaches 79.3\% ($p_{\text{Holm}} = 0.00008$ vs.\ AWE). On Native first-hit tasks, the gap widens with object count. Soft Play reaches 94.7\% on Double and 76.7\% on Triple (versus 53.3\% and 20.7\% for AWE), reusing only Double and Triple play for Single. Four controls leave this gap intact. Conditioning the 10.2M flat Transformer on 2D descriptors alone reaches 40.7\% Released ($p_{\text{Holm}} = 0.530$ vs.\ 3D-teacher, App.\ Table~\ref{tab:motor_and_2d_contrasts}). Relabeling AWE transitions to measured closure yields 63/150 versus 62/150 (App.~\ref{app:lag_and_awe}). On Bank~A, ACT-style ensembling (35.3\%) fails to help and DVAC-style chunking drops to 28.0\% ($p_{\text{Holm}} = 0.030$ vs.\ 40.7\% consensus, App.\ Table~\ref{tab:act_dvac}). Matching data exposure via Intervention-Replay and Source-Union stays at 33.3\% to 40.0\% on Bank~B (App.\ Table~\ref{tab:fairness}). On cubes, this gap reflects the joint effect of 3D contact grounding and discrete ordering.

\textbf{Where Baselines Fail, Native Stability, and Swaps.} Per-task breakdowns (App.\ Table~\ref{tab:per_family}) show flat CNN and AWE solving 29/30 Bank~B Single tasks after withdrawal, yet collapsing on Swap (1/30), Stack (1/45), and Native Triple Cycle and Stack (0/30). On Bank~B Single, flat CNN drops from 29/30 Released to 3/30 Primary, hovering with closed fingers at 165.7~mm median height error in 26/30 trials until the probe forces release, whereas Source-Union flat and AWE reach 30/30 Primary autonomously. In full-budget native extensions (App.\ Table~\ref{tab:native_stability}), Soft Play reaches 91.3\% Released on Double (24/30 Stack vs.\ 15/30 for fixed-phase neural Flow) and 72.7\% on Triple, versus 56.0\% and 30.0\% for flat CNN, while three-cube stacking stays near zero (0/30 Soft Play, 1/30 hard snapping). Trace audits of Bank~B Swaps show Soft Play (29/30) and hard snapping (30/30) use zero explicit off-goal detours, clearing occupied targets through repeated attempts, lateral slides, and temporary stacking (App.~\ref{app:internal_and_exec}).

\begin{wrapfigure}{r}{0.5\textwidth}
\centering
  \includegraphics[width=\linewidth]{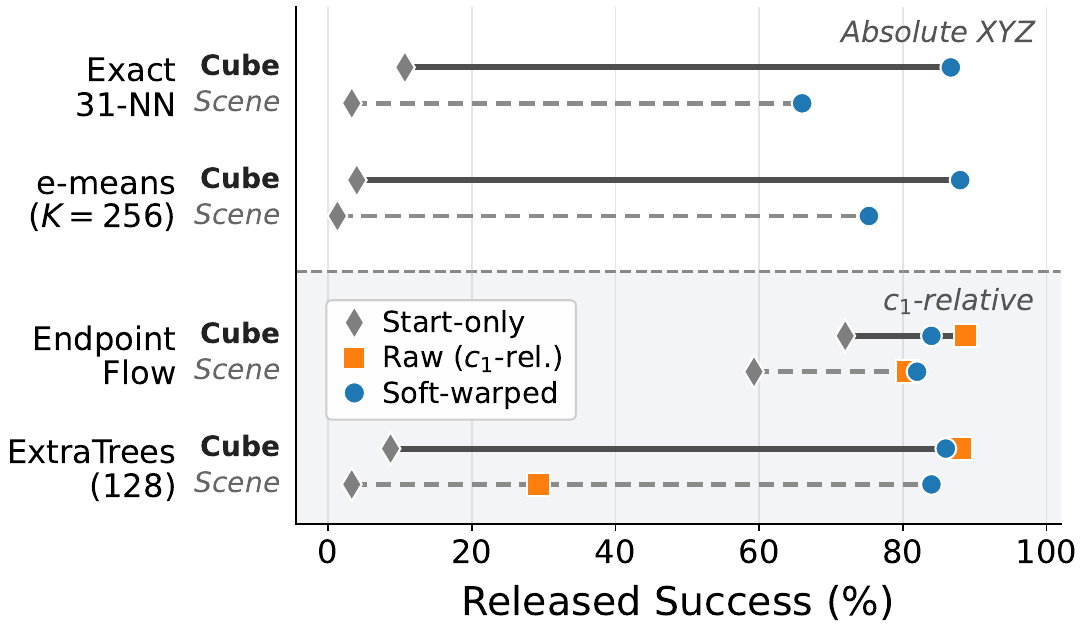}
\caption{\textbf{Contact anchoring across prediction frames and domains.} Released success ($n=150$) on Cube Bank~B (top solid) and Scene Oracle (bottom dashed). The horizontal divider separates absolute-coordinate retrieval from first-contact-relative ($c_1$-relative) regressors. Start-only translation degrades every generator, while soft warping anchors both contacts and lifts ExtraTrees on Scene from 29.3\% raw to 84.0\% (App.\ Tables~\ref{tab:soft_contrasts} and~\ref{tab:scene_motion}).}
\label{fig:3}
\end{wrapfigure}

\paragraph{Contact Anchoring, Cross-Regime Transfer, and Timing.}
Removing soft warping splits generators by prediction frame (Figure~\ref{fig:3}, Table~\ref{tab:interface_attribution}, and App.\ Tables~\ref{tab:soft_contrasts} and~\ref{tab:scene_motion}). Under start-only translation, absolute-coordinate retrieval collapses on Bank~B (10.7\% exact $k$-NN, 4.0\% e-means, $p_{\text{Holm}} \le 0.00014$) and Scene (3.3\%, 1.3\%). Executed raw in their first-contact-relative frame, both regressors stay strong on Bank~B (88.7\% Flow, 88.0\% ExtraTrees, $p_{\text{Holm}} \ge 0.636$ vs.\ soft). On articulated Scene tasks, however, single-contact anchoring leaves a wide gap. Raw Flow holds 80.7\% ($p_{\text{Holm}} = 0.814$ vs.\ soft), whereas raw ExtraTrees drops to 29.3\% from unanchored second-contact drift (19.8~mm median nearest-waypoint miss versus 8.8~mm for raw Flow). Anchoring both contacts via soft warping closes that gap by lifting ExtraTrees to 84.0\% ($+54.7$~pp, $p_{\text{Holm}} = 0.00002$). Rigidly shifting either regressor onto the current start hurts both regressors in either domain ($p_{\text{Holm}} \le 0.00004$ vs.\ raw) by displacing the first contact. Contact anchoring therefore drives execution, generator expressivity still matters under single-contact articulated anchoring, and dual-contact anchoring removes the observed gap between them. By contrast, rigid six-phase keyframes solve cubes (85.3\%) but score 0.0\% on Scene (moving only 50/50 cubes), and hard snapping drops from 88.7\% on cubes to 23.3\% on Scene as button presses close the fingers away from contact, causing 217/250 double toggles. Once softly anchored, all four generators reach 84.0\% to 88.0\% on cubes and 66.0\% to 84.0\% on Scene (242 to 250/250 single toggles), with ExtraTrees performing comparably to neural flow in both regimes. Meanwhile, e-means cuts Cube query time to 0.51~ms in 0.50~MB and performs comparably to Lloyd $k$-means++ under hard snapping (87.3\% vs.\ 88.0\%, $p_{\text{Holm}} = 1.000$). Matched-schedule controls show no gain from a neural tracker over proportional tracking (App.\ Table~\ref{tab:motor_and_2d_contrasts}). Finally, although physical finger arrest lags gripper-close commands by a median of 2 to 4 steps across over 45,000 play events (App.~\ref{app:lag_and_awe}), soft warping absorbs moderate timing offsets on Bank~B (App.\ Figure~\ref{fig:4}). Success stays between 83.3\% and 90.7\% Released across $\Delta t \in \{-5, 0, +5, +10\}$ and drops significantly only at $\Delta t = -10$ (69.3\%, $-17.3$~pp, $p_{\text{Holm}} = 0.0025$, versus 12.7\% for the fixed-phase neural tracker).

\textbf{Which Hierarchy Components Are Necessary.} Predicting 3D targets from isolated 2D crops drops Bank~B stacking to 11.1\% (5/45) and Released success to 70.0\% ($-16.7$~pp vs.\ Soft Play, $p_{\text{Holm}} = 0.00028$, Table~\ref{tab:interface_attribution}). A parameter-matched Pooled-Context MLP reaches the same 86.7\% Released rate as Set-Attention ($p_{\text{Holm}} = 1.000$), suggesting scene context matters more than attention. Removing witness weighting dips success to 82.0\% ($p_{\text{Holm}} = 0.640$). Downstream, the passive zero-intervention density selector (RCD) stays close to the 192-trace active selector, reaching 84.0\% on Bank~B ($p_{\text{Holm}} = 0.640$) and 82.0\% on Bank~A ($p_{\text{Holm}} = 0.756$, App.\ Table~\ref{tab:zero_retry}). Simpler 2D visual-only stopping reaches 90.0\% Released on both banks ($p_{\text{Holm}} \ge 0.140$), cutting stack restart losses from 9 to 3 (11 to 4 under hard snapping, 92.7\%) with zero false holds. Offline goal-conditioned RL scores~\citep{park_hiql_2023,zhou_flattening_2025,ahn_option-aware_2025} appear in App.\ Table~\ref{tab:literature_context} strictly to contextualize task difficulty.

\textbf{Sensor Decoupling and Articulated Visual Grounding.} Under frozen Bank~B perturbations (App.\ Table~\ref{tab:robustness}), Soft Play retains 71.3\% Released under photometric jitter and 74.0\% under Gaussian RGB noise ($\sigma = 10$), outperforming the fixed-phase neural tracker (31.3\% and 13.3\%, $+40.0$ and $+60.7$~pp, $p_{\text{Holm}} < 0.001$) and flat policies (0.0\% to 8.0\%). Both hierarchies pick bitwise-identical first targets on 150/150 noisy trials (5.01~mm vs.\ 4.69~mm clean error), yet early lifts of at least 40~mm within 100 steps plunge from 148 (proportional) to 24 (neural), localizing the collapse to post-selection execution rather than readout failure (App.~\ref{app:robustness}). Conversely, a $\pm 5$~cm camera shift corrupts the static-camera readout directly (44.60~mm pick error), dropping Soft Play to 14.7\% while flat policies hold 40.0\% to 40.7\% via visual servoing. On \texttt{visual-scene-play-v0}, offline RGB regression across 100,100 frames reaches median errors of 11.9~mm on cubes, 16.5~mm on drawers, and 11.6~mm on windows (8.9~mm unlocked vs.\ 41.9~mm locked, App.\ Table~\ref{tab:scene_vision}). On 30 paired \texttt{open} trials with prescribed order and yaw, visual anchors solve 7/30 (23.3\%, 27/30 windows and 8/30 drawers) versus 16/30 (53.3\%) with oracle anchors, limited mainly by 33.6~mm median drawer destination error (App.~\ref{app:scene}).

\section{Limitations}
\label{sec:limitations}

{\setlength{\parskip}{3pt}
\textbf{Scope, Perception, and Structure.} All experiments run in simulation with fixed yaw, omitting real hardware and full 6-DoF grasping. Cube perception uses background subtraction, color clustering, and size filtering, excluding visually identical or deformable objects and clutter. Cube gains over flat policies and AWE jointly reflect contact grounding and discrete ordering, and hierarchical offline RL falls outside our contract (App.~\ref{app:literature_context}). On \texttt{visual-scene-play-v0}, the motion study supplies oracle reset anchors (plus a 25~mm press offset), yaw, and order over a separate play library. The offline RGB regressor uses a heuristic five-slot inventory, and its low button errors reflect fixed sites rather than visual localization or lock awareness (App.~\ref{app:scene}).

\textbf{Observability, Planning, and Stacking.} Single-frame $64 \times 64$ RGB cannot resolve occluded states or latent locks, as a 60~mm shift inside a closed drawer causes zero pixel change. Low resolution also limits visual drawer placement and stacking, leaving Soft Play at 0/30 released three-cube stacks (App.\ Table~\ref{tab:native_stability}). Because micro-slips compound under depth-3 open-loop lookahead (App.~\ref{app:exploratory_wm}), closed-loop regrounding between moves and within-stroke handle feedback remain essential.

\textbf{Viewpoint Sensitivity.} Proprioceptive tracking resists photometric jitter and RGB noise (Appendix Table~\ref{tab:robustness}), yet the readout remains tied to an uncalibrated static camera. A $\pm 5$~cm camera shift drops Soft Play from 86.7\% to 14.7\%, while flat policies hold 40.0\% to 40.7\% via visual servoing. Online camera-to-robot pose estimators such as CtRNet~\citep{lu_markerless_2023} or RoboPEPP~\citep{goswami_robopepp_2025} could update extrinsics directly from robot links without manual recalibration.
\par}

\section{Conclusion}

{\setlength{\parskip}{1pt}

This paper examines what enables success in multi-object manipulation learned from unstructured monocular play and proprioception. We found that within our experimental framework, contact anchoring via soft warping or a contact-relative frame drives the gain. Trajectory generator choice still matters when only the first articulated contact is anchored, yet with both start and end contacts anchored under a proportional tracker, ExtraTrees and clustered play perform comparably to neural flow matching. With discrete ordering, these three methods reach 84.0\% to 88.0\% Released success on OGBench Cube, while flat policies plateau at 38.0\% to 40.7\% despite scaling, chunk tuning, or auxiliary 3D features. On OGBench Scene, the contact-anchored methods reach 75.3\% to 84.0\% given oracle anchors, yaw, and order (0.0\% for rigid templates), while RGB anchors solve 7/30 versus 16/30 on \texttt{open}. Pooled-context MLPs perform similarly to attention, and 2D mask stopping is comparable to or above 3D elevation checks. Our audits expose hovering without release, proprioceptive noise resilience, and limits in camera shifts, open-loop planning, and three-cube stacking.

Rather than advocating specialized pipelines, these findings argue for embedding geometric priors into future generative models. Expressing actions in learned contact-relative frames and structuring execution around self-supervised contact endpoints offers a path towards increased precision without sacrificing generality.
\par}


\newpage
\bibliography{prefab2027}

\begin{thebibliography}{77}
\providecommand{\natexlab}[1]{#1}
\providecommand{\url}[1]{\texttt{#1}}
\expandafter\ifx\csname urlstyle\endcsname\relax
  \providecommand{\doi}[1]{doi: #1}\else
  \providecommand{\doi}{doi: \begingroup \urlstyle{rm}\Url}\fi

\bibitem[Agia et~al.(2023)Agia, Migimatsu, Wu, and Bohg]{agia_stap_2023}
Christopher Agia, Toki Migimatsu, Jiajun Wu, and Jeannette Bohg.
\newblock {STAP}: {Sequencing} {Task}-{Agnostic} {Policies}.
\newblock In \emph{2023 {IEEE} {International} {Conference} on {Robotics} and {Automation} ({ICRA})}, pp.\  7951--7958, May 2023.
\newblock \doi{10.1109/ICRA48891.2023.10160220}.
\newblock URL \url{https://ieeexplore.ieee.org/abstract/document/10160220}.

\bibitem[Ahn et~al.(2025)Ahn, Choi, Han, and Moon]{ahn_option-aware_2025}
Hongjoon Ahn, Heewoong Choi, Jisu Han, and Taesup Moon.
\newblock Option-aware {Temporally} {Abstracted} {Value} for {Offline} {Goal}-{Conditioned} {Reinforcement} {Learning}.
\newblock In \emph{Advances in {Neural} {Information} {Processing} {Systems}}, volume 38, Main Conference, pp.\  99833--99861. Curran Associates, Inc., 2025.
\newblock \doi{10.52202/085713-3337}.
\newblock URL \url{https://proceedings.neurips.cc/paper_files/paper/2025/hash/90080022263cddafddd4a0726f1fb186-Abstract-Conference.html}.

\bibitem[Assran et~al.(2025)Assran, Bardes, Fan, Garrido, Howes, Komeili, Muckley, Rizvi, Roberts, Sinha, Zholus, Arnaud, Gejji, Martin, Hogan, Dugas, Bojanowski, Khalidov, Labatut, Massa, Szafraniec, Krishnakumar, Li, Ma, Chandar, Meier, LeCun, Rabbat, and Ballas]{assran_v-jepa_2025}
Mido Assran, Adrien Bardes, David Fan, Quentin Garrido, Russell Howes, Mojtaba Komeili, Matthew Muckley, Ammar Rizvi, Claire Roberts, Koustuv Sinha, Artem Zholus, Sergio Arnaud, Abha Gejji, Ada Martin, Francois~Robert Hogan, Daniel Dugas, Piotr Bojanowski, Vasil Khalidov, Patrick Labatut, Francisco Massa, Marc Szafraniec, Kapil Krishnakumar, Yong Li, Xiaodong Ma, Sarath Chandar, Franziska Meier, Yann LeCun, Michael Rabbat, and Nicolas Ballas.
\newblock V-{JEPA} 2: {Self}-{Supervised} {Video} {Models} {Enable} {Understanding}, {Prediction} and {Planning}, June 2025.
\newblock URL \url{http://arxiv.org/abs/2506.09985}.
\newblock arXiv:2506.09985 [cs.AI].

\bibitem[Belkhale \& Sadigh(2023)Belkhale and Sadigh]{belkhale_plato_2023}
Suneel Belkhale and Dorsa Sadigh.
\newblock {PLATO}: {Predicting} {Latent} {Affordances} {Through} {Object}-{Centric} {Play}.
\newblock In \emph{Proceedings of {The} 6th {Conference} on {Robot} {Learning}}, pp.\  1424--1434. PMLR, March 2023.
\newblock URL \url{https://proceedings.mlr.press/v205/belkhale23a.html}.

\bibitem[Belkhale et~al.(2023{\natexlab{a}})Belkhale, Cui, and Sadigh]{belkhale_data_2023}
Suneel Belkhale, Yuchen Cui, and Dorsa Sadigh.
\newblock Data {Quality} in {Imitation} {Learning}.
\newblock In \emph{Advances in {Neural} {Information} {Processing} {Systems}}, volume~36, pp.\  80375--80395. Curran Associates, Inc., 2023{\natexlab{a}}.
\newblock \doi{10.52202/075280-3524}.
\newblock URL \url{https://proceedings.neurips.cc/paper_files/paper/2023/hash/fe692980c5d9732cf153ce27947653a7-Abstract-Conference.html}.

\bibitem[Belkhale et~al.(2023{\natexlab{b}})Belkhale, Cui, and Sadigh]{belkhale_hydra_2023}
Suneel Belkhale, Yuchen Cui, and Dorsa Sadigh.
\newblock {HYDRA}: {Hybrid} {Robot} {Actions} for {Imitation} {Learning}.
\newblock In \emph{Proceedings of {The} 7th {Conference} on {Robot} {Learning}}, pp.\  2113--2133. PMLR, December 2023{\natexlab{b}}.
\newblock URL \url{https://proceedings.mlr.press/v229/belkhale23a.html}.

\bibitem[Bessa et~al.(2026)Bessa, Mazaré, Szilvasy, Cabannes, Touvron, Picard, Douze, and Jégou]{bessa_e-means_2026}
Swann Bessa, Pierre-Emmanuel Mazaré, Gergely Szilvasy, Loic Cabannes, Hugo Touvron, David Picard, Matthijs Douze, and Hervé Jégou.
\newblock e-means: outperforming k-means (in one-tenth the epochs), November 2026.
\newblock URL \url{http://arxiv.org/abs/2611.09501}.
\newblock arXiv:2611.09501 [cs.LG].

\bibitem[Black et~al.(2025)Black, Galliker, and Levine]{black_real-time_2026}
Kevin Black, Manuel~Y. Galliker, and Sergey Levine.
\newblock Real-time execution of action chunking flow policies.
\newblock In \emph{Proceedings of the 39th {International} {Conference} on {Neural} {Information} {Processing} {Systems}}, volume~38 of \emph{{NIPS} '25}, pp.\  33383--33407, Red Hook, NY, USA, October 2025. Curran Associates Inc.
\newblock \doi{10.52202/085713-1122}.
\newblock URL \url{https://doi.org/10.52202/085713-1122}.

\bibitem[Bohg et~al.(2017)Bohg, Hausman, Sankaran, Brock, Kragic, Schaal, and Sukhatme]{bohg_interactive_2017}
Jeannette Bohg, Karol Hausman, Bharath Sankaran, Oliver Brock, Danica Kragic, Stefan Schaal, and Gaurav~S. Sukhatme.
\newblock Interactive {Perception}: {Leveraging} {Action} in {Perception} and {Perception} in {Action}.
\newblock \emph{IEEE Transactions on Robotics}, 33\penalty0 (6):\penalty0 1273--1291, December 2017.
\newblock ISSN 1941-0468.
\newblock \doi{10.1109/TRO.2017.2721939}.
\newblock URL \url{https://ieeexplore.ieee.org/document/8007233}.

\bibitem[Borja-Diaz et~al.(2022)Borja-Diaz, Mees, Kalweit, Hermann, Boedecker, and Burgard]{borja-diaz_affordance_2022}
Jessica Borja-Diaz, Oier Mees, Gabriel Kalweit, Lukas Hermann, Joschka Boedecker, and Wolfram Burgard.
\newblock Affordance {Learning} from {Play} for {Sample}-{Efficient} {Policy} {Learning}.
\newblock In \emph{2022 {International} {Conference} on {Robotics} and {Automation} ({ICRA})}, pp.\  6372--6378, May 2022.
\newblock \doi{10.1109/ICRA46639.2022.9811889}.
\newblock URL \url{https://ieeexplore.ieee.org/abstract/document/9811889}.

\bibitem[Calinon(2016)]{calinon_tutorial_2016}
Sylvain Calinon.
\newblock A tutorial on task-parameterized movement learning and retrieval.
\newblock \emph{Intelligent Service Robotics}, 9\penalty0 (1):\penalty0 1--29, January 2016.
\newblock ISSN 1861-2784.
\newblock \doi{10.1007/s11370-015-0187-9}.
\newblock URL \url{https://doi.org/10.1007/s11370-015-0187-9}.

\bibitem[Chen et~al.(2026)Chen, Gao, Ge, Ban, Wang, Xiong, Zeng, and Zhu]{chen_proprioceptive-visual_2026}
Yurun Chen, Tianyuan Gao, Yizhong Ge, Shikun Ban, Yizhou Wang, Hongkai Xiong, Wenjun Zeng, and Wentao Zhu.
\newblock Proprioceptive-visual correspondence enables self-other distinction in humanoid robots, June 2026.
\newblock URL \url{http://arxiv.org/abs/2606.13222}.
\newblock arXiv:2606.13222 [cs.RO].

\bibitem[Chi et~al.(2025)Chi, Xu, Feng, Cousineau, Du, Burchfiel, Tedrake, and Song]{chi_diffusion_2025}
Cheng Chi, Zhenjia Xu, Siyuan Feng, Eric Cousineau, Yilun Du, Benjamin Burchfiel, Russ Tedrake, and Shuran Song.
\newblock Diffusion policy: {Visuomotor} policy learning via action diffusion.
\newblock \emph{The International Journal of Robotics Research}, 44\penalty0 (10-11):\penalty0 1684--1704, September 2025.
\newblock ISSN 0278-3649.
\newblock \doi{10.1177/02783649241273668}.
\newblock URL \url{https://doi.org/10.1177/02783649241273668}.

\bibitem[Cui et~al.(2026)Cui, Rayyan, Etukuru, Tan, Andrianarivo, Wu, Teng, et~al.]{cui_contact-anchored_2026}
Zichen~Jeff Cui, Omar Rayyan, Haritheja Etukuru, Bowen Tan, Zavier Andrianarivo, Kevin~Yuanbo Wu, Zicheng Teng, et~al.
\newblock Contact-{Anchored} {Policies}: {Contact} {Conditioning} {Creates} {Strong} {Robot} {Utility} {Models}.
\newblock In \emph{Robotics: {Science} and {Systems} {XXII}}. Robotics: Science and Systems, July 2026.
\newblock URL \url{https://www.roboticsproceedings.org/rss22/p141.pdf}.

\bibitem[Dalal et~al.(2021)Dalal, Pathak, and Salakhutdinov]{dalal_accelerating_2021}
Murtaza Dalal, Deepak Pathak, and Russ~R Salakhutdinov.
\newblock Accelerating {Robotic} {Reinforcement} {Learning} via {Parameterized} {Action} {Primitives}.
\newblock In \emph{Advances in {Neural} {Information} {Processing} {Systems}}, volume~34, pp.\  21847--21859. Curran Associates, Inc., 2021.
\newblock URL \url{https://proceedings.neurips.cc/paper_files/paper/2021/hash/b6846b0186a035fcc76b1b1d26fd42fa-Abstract.html}.

\bibitem[Daniel et~al.(2026)Daniel, Qi, Haramati, Zadeh, Li, Tamar, Pathak, and Held]{daniel_latent_2026}
Tal Daniel, Carl Qi, Dan Haramati, Amir Zadeh, Chuan Li, Aviv Tamar, Deepak Pathak, and David Held.
\newblock Latent {Particle} {World} {Models}: {Self}-supervised {Object}-centric {Stochastic} {Dynamics} {Modeling}.
\newblock \emph{International Conference on Learning Representations}, 2026:\penalty0 127719--127767, April 2026.
\newblock URL \url{https://proceedings.iclr.cc/paper_files/paper/2026/hash/cf7ba4b2d14e0f6a0e8247af77745094-Abstract-Conference.html}.

\bibitem[Dogan et~al.(2026)Dogan, Sun, Xu, Wu, Peng, Hong, and Cui]{dogan_visible_2026}
Metin~Alp Dogan, Edward Sun, Feng Xu, Daniel Wu, Allen Peng, Dennis Hong, and Yuchen Cui.
\newblock Visible {Touch}: {Rendering} {Contact} for {Visuomotor} {Policies}, September 2026.
\newblock URL \url{https://arxiv.org/abs/2609.14156v2}.

\bibitem[Eysenbach et~al.(2022)Eysenbach, Zhang, Levine, and Salakhutdinov]{eysenbach_contrastive_2022}
Benjamin Eysenbach, Tianjun Zhang, Sergey Levine, and Russ~R Salakhutdinov.
\newblock Contrastive {Learning} as {Goal}-{Conditioned} {Reinforcement} {Learning}.
\newblock In \emph{Advances in {Neural} {Information} {Processing} {Systems}}, volume~35, pp.\  35603--35620. Curran Associates, Inc., 2022.
\newblock \doi{10.52202/068431-2580}.
\newblock URL \url{https://proceedings.neurips.cc/paper_files/paper/2022/hash/e7663e974c4ee7a2b475a4775201ce1f-Abstract-Conference.html}.

\bibitem[Feng et~al.(2026)Feng, Cheng, Shi, Han, Yan, Hong, Tian, and Jiang]{feng_denoising_2026}
Xiangdong Feng, Yuxuan Cheng, Chen Shi, Boyao Han, Yuxuan Yan, Yitong Hong, Zhuotao Tian, and Li~Jiang.
\newblock Denoising {Tells} {When} to {Replan}: {Denoising}-{Variance} {Adaptive} {Chunking} for {Flow}-{Based} {Robot} {Policies}, June 2026.
\newblock URL \url{https://arxiv.org/abs/2606.03847v1}.

\bibitem[Florence et~al.(2018)Florence, Manuelli, and Tedrake]{florence_dense_2018}
Peter~R. Florence, Lucas Manuelli, and Russ Tedrake.
\newblock Dense {Object} {Nets}: {Learning} {Dense} {Visual} {Object} {Descriptors} {By} and {For} {Robotic} {Manipulation}, September 2018.
\newblock URL \url{http://arxiv.org/abs/1806.08756}.
\newblock arXiv:1806.08756 [cs.RO].

\bibitem[Florence et~al.(2020)Florence, Corso, and Griffin]{florence_robot-supervised_2020}
Victoria Florence, Jason~J. Corso, and Brent Griffin.
\newblock Robot-{Supervised} {Learning} for {Object} {Segmentation}.
\newblock In \emph{2020 {IEEE} {International} {Conference} on {Robotics} and {Automation} ({ICRA})}, pp.\  1343--1349, May 2020.
\newblock \doi{10.1109/ICRA40945.2020.9196543}.
\newblock URL \url{https://ieeexplore.ieee.org/abstract/document/9196543}.
\newblock ISSN: 2577-087X.

\bibitem[Fu et~al.(2026)Fu, Song, Hu, and Detry]{fu_foci_2026}
Ze~Fu, Pinhao Song, Yutong Hu, and Renaud Detry.
\newblock {FOCI} {Policy}: {Focus} on {Object}-{Centric} {Interactions} for {Relational} {Manipulation} {Policies}, September 2026.
\newblock URL \url{http://arxiv.org/abs/2609.08743}.
\newblock arXiv:2609.08743 [cs.RO].

\bibitem[Garrett et~al.(2021)Garrett, Chitnis, Holladay, Kim, Silver, Kaelbling, and Lozano-Pérez]{garrett_integrated_2021}
Caelan~Reed Garrett, Rohan Chitnis, Rachel Holladay, Beomjoon Kim, Tom Silver, Leslie~Pack Kaelbling, and Tomás Lozano-Pérez.
\newblock Integrated {Task} and {Motion} {Planning}.
\newblock \emph{Annual Review of Control, Robotics, and Autonomous Systems}, 4:\penalty0 265--293, 2021.
\newblock ISSN 2573-5144.
\newblock \doi{10.1146/annurev-control-091420-084139}.
\newblock URL \url{https://www.annualreviews.org/content/journals/10.1146/annurev-control-091420-084139}.

\bibitem[Gervet et~al.(2023)Gervet, Xian, Gkanatsios, and Fragkiadaki]{gervet_act3d_2023}
Theophile Gervet, Zhou Xian, Nikolaos Gkanatsios, and Katerina Fragkiadaki.
\newblock {Act3D}: {3D} {Feature} {Field} {Transformers} for {Multi}-{Task} {Robotic} {Manipulation}, October 2023.
\newblock URL \url{http://arxiv.org/abs/2306.17817}.
\newblock arXiv:2306.17817 [cs.RO].

\bibitem[Gireesh et~al.(2026)Gireesh, Ju, and Wang]{gireesh_adaptive_2026}
Nandiraju Gireesh, Yuanliang Ju, and He~Wang.
\newblock Adaptive {Q}-{Chunking} for {Offline}-to-{Online} {Reinforcement} {Learning}, May 2026.
\newblock URL \url{https://arxiv.org/abs/2605.05544v1}.

\bibitem[Goswami et~al.(2025)Goswami, Krishnamurthy, LeCun, and Khorrami]{goswami_robopepp_2025}
Raktim~Gautam Goswami, Prashanth Krishnamurthy, Yann LeCun, and Farshad Khorrami.
\newblock {RoboPEPP}: {Vision}-{Based} {Robot} {Pose} and {Joint} {Angle} {Estimation} through {Embedding} {Predictive} {Pre}-{Training}.
\newblock In \emph{2025 {IEEE}/{CVF} {Conference} on {Computer} {Vision} and {Pattern} {Recognition} ({CVPR})}, pp.\  6930--6939, June 2025.
\newblock \doi{10.1109/CVPR52734.2025.00650}.
\newblock URL \url{https://ieeexplore.ieee.org/abstract/document/11094487}.
\newblock ISSN: 2575-7075.

\bibitem[Goswami et~al.(2026)Goswami, Krishnamurthy, LeCun, and Khorrami]{goswami_unifying_2026}
Raktim~Gautam Goswami, Prashanth Krishnamurthy, Yann LeCun, and Farshad Khorrami.
\newblock Unifying {Object}-{Centric} {World} {Models} and {Diffusion} {Policy}: {A} {Hierarchical} {Framework} for {Multi}-{Stage} {Robotic} {Tasks}, June 2026.
\newblock URL \url{https://arxiv.org/abs/2606.08775v2}.

\bibitem[Gupta et~al.(2019)Gupta, Kumar, Lynch, Levine, and Hausman]{gupta_relay_2019}
Abhishek Gupta, Vikash Kumar, Corey Lynch, Sergey Levine, and Karol Hausman.
\newblock Relay {Policy} {Learning}: {Solving} {Long}-{Horizon} {Tasks} via {Imitation} and {Reinforcement} {Learning}, October 2019.
\newblock URL \url{http://arxiv.org/abs/1910.11956}.
\newblock arXiv:1910.11956 [cs.LG].

\bibitem[Haramati et~al.(2024)Haramati, Daniel, and Tamar]{haramati_entity-centric_2024}
Dan Haramati, Tal Daniel, and Aviv Tamar.
\newblock Entity-{Centric} {Reinforcement} {Learning} for {Object} {Manipulation} from {Pixels}.
\newblock \emph{International Conference on Learning Representations}, 2024:\penalty0 29980--30014, May 2024.
\newblock URL \url{https://proceedings.iclr.cc/paper_files/paper/2024/hash/804dbf8d3b8eee1ef875c6857efc64eb-Abstract-Conference.html}.

\bibitem[Haramati et~al.(2026)Haramati, Qi, Daniel, Zhang, Tamar, and Konidaris]{haramati_hierarchical_2026-1}
Dan Haramati, Carl Qi, Tal Daniel, Amy Zhang, Aviv Tamar, and George~D. Konidaris.
\newblock Hierarchical {Entity}-centric {Reinforcement} {Learning} with {Factored} {Subgoal} {Diffusion}.
\newblock \emph{International Conference on Learning Representations}, 2026:\penalty0 137484--137510, April 2026.
\newblock URL \url{https://proceedings.iclr.cc/paper_files/paper/2026/hash/de2bc3eed995c24307e8011161ac1438-Abstract-Conference.html}.

\bibitem[Heppert et~al.(2024)Heppert, Argus, Welschehold, Brox, and Valada]{heppert_ditto_2024}
Nick Heppert, Max Argus, Tim Welschehold, Thomas Brox, and Abhinav Valada.
\newblock {DITTO}: {Demonstration} {Imitation} by {Trajectory} {Transformation}.
\newblock In \emph{2024 {IEEE}/{RSJ} {International} {Conference} on {Intelligent} {Robots} and {Systems} ({IROS})}, pp.\  7565--7572, October 2024.
\newblock \doi{10.1109/IROS58592.2024.10801982}.
\newblock URL \url{https://ieeexplore.ieee.org/abstract/document/10801982}.
\newblock ISSN: 2153-0866.

\bibitem[Hu \& Xu(2026)Hu and Xu]{hu_vpflow_2026}
Yunzhe Hu and Dong Xu.
\newblock {VPFlow}: {Value}-{Predictive} {Planning} with {Imperfect} {World} {Models} for {Offline} {Goal} {Reaching}, October 2026.
\newblock URL \url{http://arxiv.org/abs/2610.27280}.
\newblock arXiv:2610.27280 [cs.LG].

\bibitem[James et~al.(2022)James, Wada, Laidlow, and Davison]{james_coarse--fine_2022}
Stephen James, Kentaro Wada, Tristan Laidlow, and Andrew~J. Davison.
\newblock Coarse-to-{Fine} {Q}-attention: {Efficient} {Learning} for {Visual} {Robotic} {Manipulation} via {Discretisation}.
\newblock In \emph{2022 {IEEE}/{CVF} {Conference} on {Computer} {Vision} and {Pattern} {Recognition} ({CVPR})}, pp.\  13729--13738. IEEE Computer Society, June 2022.
\newblock ISBN 978-1-6654-6946-3.
\newblock \doi{10.1109/CVPR52688.2022.01337}.
\newblock URL \url{https://www.computer.org/csdl/proceedings-article/cvpr/2022/694600n3729/1H1n6FgAEvu}.

\bibitem[Johns(2021)]{johns_coarse--fine_2021}
Edward Johns.
\newblock Coarse-to-{Fine} {Imitation} {Learning}: {Robot} {Manipulation} from a {Single} {Demonstration}.
\newblock In \emph{2021 {IEEE} {International} {Conference} on {Robotics} and {Automation} ({ICRA})}, pp.\  4613--4619, May 2021.
\newblock \doi{10.1109/ICRA48506.2021.9560942}.
\newblock URL \url{https://ieeexplore.ieee.org/abstract/document/9560942}.
\newblock ISSN: 2577-087X.

\bibitem[Kaelbling \& Lozano-Pérez(2011)Kaelbling and Lozano-Pérez]{kaelbling_hierarchical_2011}
Leslie~Pack Kaelbling and Tomás Lozano-Pérez.
\newblock Hierarchical task and motion planning in the now.
\newblock In \emph{2011 {IEEE} {International} {Conference} on {Robotics} and {Automation}}, pp.\  1470--1477, May 2011.
\newblock \doi{10.1109/ICRA.2011.5980391}.
\newblock URL \url{https://ieeexplore.ieee.org/document/5980391}.
\newblock ISSN: 1050-4729.

\bibitem[Konidaris et~al.(2018)Konidaris, Kaelbling, and Lozano-Perez]{konidaris_skills_2018}
George Konidaris, Leslie~Pack Kaelbling, and Tomas Lozano-Perez.
\newblock From {Skills} to {Symbols}: {Learning} {Symbolic} {Representations} for {Abstract} {High}-{Level} {Planning}.
\newblock \emph{Journal of Artificial Intelligence Research}, 61:\penalty0 215--289, January 2018.
\newblock ISSN 1076-9757.
\newblock \doi{10.1613/jair.5575}.
\newblock URL \url{https://www.jair.org/index.php/jair/article/view/11175}.

\bibitem[Kostrikov et~al.(2021)Kostrikov, Nair, and Levine]{kostrikov_offline_2021}
Ilya Kostrikov, Ashvin Nair, and Sergey Levine.
\newblock Offline {Reinforcement} {Learning} with {Implicit} {Q}-{Learning}, October 2021.
\newblock URL \url{https://arxiv.org/abs/2110.06169v1}.

\bibitem[Lee et~al.(2019)Lee, Lee, Kim, Kosiorek, Choi, and Teh]{lee_set_2019}
Juho Lee, Yoonho Lee, Jungtaek Kim, Adam Kosiorek, Seungjin Choi, and Yee~Whye Teh.
\newblock Set {Transformer}: {A} {Framework} for {Attention}-based {Permutation}-{Invariant} {Neural} {Networks}.
\newblock In \emph{Proceedings of the 36th {International} {Conference} on {Machine} {Learning}}, pp.\  3744--3753. PMLR, May 2019.
\newblock URL \url{https://proceedings.mlr.press/v97/lee19d.html}.

\bibitem[Lee et~al.(2026)Lee, Luo, Tong, and Choi]{lee_refining_2026}
Kyowoon Lee, Yunhao Luo, Anh Tong, and Jaesik Choi.
\newblock Refining {Compositional} {Diffusion} for {Reliable} {Long}-{Horizon} {Planning}, May 2026.
\newblock URL \url{https://arxiv.org/abs/2605.03075v2}.

\bibitem[Lei et~al.(2026{\natexlab{a}})Lei, Wang, Zhang, and Wang]{lei_qhyer_2026}
Xing Lei, Jincheng Wang, Xuetao Zhang, and Donglin Wang.
\newblock {QHyer}: {Q}-conditioned {Hybrid} {Attention}-mamba {Transformer} for {Offline} {Goal}-conditioned {RL}, May 2026{\natexlab{a}}.
\newblock URL \url{http://arxiv.org/abs/2605.01862}.
\newblock arXiv:2605.01862 [cs.LG].

\bibitem[Lei et~al.(2026{\natexlab{b}})Lei, Yang, Zhang, and Wang]{lei_dagr_2026}
Xing Lei, Wenyan Yang, Xuetao Zhang, and Donglin Wang.
\newblock {DAGR}: {State}-{Conditioned} {Goal} {Representations} via {Difference}-{Aware} {Goal} {Cross}-{Attention}, October 2026{\natexlab{b}}.
\newblock URL \url{http://arxiv.org/abs/2607.13731}.
\newblock arXiv:2607.13731 [cs.LG].

\bibitem[Li et~al.(2026{\natexlab{a}})Li, Zhou, Wang, Wang, Zhao, Lou, and Li]{li_warp-jepa_2026}
Junjie Li, Zhaojiacheng Zhou, Kaixiang Wang, Zihan Wang, QingSong Zhao, Jiong Lou, and Jie Li.
\newblock {WARP}-{JEPA}: {World}-{Model}-in-the-{Loop} {Amortized} {Rollout} {Planning} for {Frozen} {Hierarchical} {Joint}-{Embedding} {Predictive} {Architectures}, November 2026{\natexlab{a}}.
\newblock URL \url{http://arxiv.org/abs/2611.10806}.
\newblock arXiv:2611.10806 [cs.AI].

\bibitem[Li et~al.(2026{\natexlab{b}})Li, Tao, Zhang, Zhao, Yue, Wang, Lv, Zhao, Chen, Liu, Huang, Luo, and Liu]{li_beyond_2026}
Peiyan Li, Yueran Tao, Enhao Zhang, Zhixuan Zhao, Chenghao Yue, Hao Wang, Lei Lv, Wentao Zhao, Jiahao Chen, Xin Liu, Kangyao Huang, Yu~Luo, and Huaping Liu.
\newblock Beyond {State}-as-{Action}: {Exploiting} {Command}-{State} {Discrepancy} for {Robot} {Imitation} {Learning}, September 2026{\natexlab{b}}.
\newblock URL \url{https://arxiv.org/abs/2609.33145v1}.

\bibitem[Li et~al.(2026{\natexlab{c}})Li, Park, and Levine]{li_decoupled_2026}
Qiyang Li, Seohong Park, and Sergey Levine.
\newblock Decoupled {Q}-{Chunking}.
\newblock \emph{International Conference on Learning Representations}, 2026:\penalty0 145315--145389, April 2026{\natexlab{c}}.
\newblock URL \url{https://proceedings.iclr.cc/paper_files/paper/2026/hash/eafa5259d9eabb1b501592475dbc82dd-Abstract-Conference.html}.

\bibitem[Lipman et~al.(2023)Lipman, Chen, Ben-Hamu, Nickel, and Le]{lipman_flow_2023}
Yaron Lipman, Ricky T.~Q. Chen, Heli Ben-Hamu, Maximilian Nickel, and Matt Le.
\newblock Flow {Matching} for {Generative} {Modeling}, February 2023.
\newblock URL \url{http://arxiv.org/abs/2210.02747}.
\newblock arXiv:2210.02747 [cs.LG].

\bibitem[Liu et~al.(2025)Liu, Hamid, Xie, Lee, Du, and Finn]{liu_bidirectional_2025}
Yuejiang Liu, Jubayer~Ibn Hamid, Annie Xie, Yoonho Lee, Maximilian Du, and Chelsea Finn.
\newblock Bidirectional {Decoding}: {Improving} {Action} {Chunking} via {Guided} {Test}-{Time} {Sampling}, April 2025.
\newblock URL \url{http://arxiv.org/abs/2408.17355}.
\newblock arXiv:2408.17355 [cs.RO].

\bibitem[Lu et~al.(2023)Lu, Richter, and Yip]{lu_markerless_2023}
Jingpei Lu, Florian Richter, and Michael~C. Yip.
\newblock Markerless {Camera}-to-{Robot} {Pose} {Estimation} via {Self}-{Supervised} {Sim}-to-{Real} {Transfer}.
\newblock In \emph{2023 {IEEE}/{CVF} {Conference} on {Computer} {Vision} and {Pattern} {Recognition} ({CVPR})}, pp.\  21296--21306, June 2023.
\newblock \doi{10.1109/CVPR52729.2023.02040}.
\newblock URL \url{https://ieeexplore.ieee.org/abstract/document/10204830}.
\newblock ISSN: 2575-7075.

\bibitem[Lynch et~al.(2020)Lynch, Khansari, Xiao, Kumar, Tompson, Levine, and Sermanet]{lynch_learning_2020}
Corey Lynch, Mohi Khansari, Ted Xiao, Vikash Kumar, Jonathan Tompson, Sergey Levine, and Pierre Sermanet.
\newblock Learning {Latent} {Plans} from {Play}.
\newblock In \emph{Proceedings of the {Conference} on {Robot} {Learning}}, pp.\  1113--1132. PMLR, May 2020.
\newblock URL \url{https://proceedings.mlr.press/v100/lynch20a.html}.

\bibitem[Maes et~al.(2026)Maes, Lidec, Scieur, LeCun, and Balestriero]{maes_leworldmodel_2026}
Lucas Maes, Quentin~Le Lidec, Damien Scieur, Yann LeCun, and Randall Balestriero.
\newblock {LeWorldModel}: {Stable} {End}-to-{End} {Joint}-{Embedding} {Predictive} {Architecture} from {Pixels}, June 2026.
\newblock URL \url{http://arxiv.org/abs/2603.19312}.
\newblock arXiv:2603.19312 [cs.LG].

\bibitem[Mandlekar et~al.(2022)Mandlekar, Xu, Wong, Nasiriany, Wang, Kulkarni, Fei-Fei, Savarese, Zhu, and Mart{\'i}n-Mart{\'i}n]{mandlekar_what_2022}
Ajay Mandlekar, Danfei Xu, Josiah Wong, Soroush Nasiriany, Chen Wang, Rohun Kulkarni, Li~Fei-Fei, Silvio Savarese, Yuke Zhu, and Roberto Mart{\'i}n-Mart{\'i}n.
\newblock What {Matters} in {Learning} from {Offline} {Human} {Demonstrations} for {Robot} {Manipulation}.
\newblock In \emph{Proceedings of the 5th {Conference} on {Robot} {Learning}}, pp.\  1678--1690. PMLR, January 2022.
\newblock URL \url{https://proceedings.mlr.press/v164/mandlekar22a/mandlekar22a.pdf}.

\bibitem[Mandlekar et~al.(2023)Mandlekar, Nasiriany, Wen, Akinola, Narang, Fan, Zhu, and Fox]{mandlekar_mimicgen_2023}
Ajay Mandlekar, Soroush Nasiriany, Bowen Wen, Iretiayo Akinola, Yashraj Narang, Linxi Fan, Yuke Zhu, and Dieter Fox.
\newblock {MimicGen}: {A} {Data} {Generation} {System} for {Scalable} {Robot} {Learning} using {Human} {Demonstrations}, October 2023.
\newblock URL \url{http://arxiv.org/abs/2310.17596}.
\newblock arXiv:2310.17596 [cs.RO].

\bibitem[Manuelli et~al.(2022)Manuelli, Gao, Florence, and Tedrake]{manuelli_kpam_2022}
Lucas Manuelli, Wei Gao, Peter Florence, and Russ Tedrake.
\newblock {KPAM}: {KeyPoint} {Affordances} for {Category}-{Level} {Robotic} {Manipulation}.
\newblock In Tamim Asfour, Eiichi Yoshida, Jaeheung Park, Henrik Christensen, and Oussama Khatib (eds.), \emph{Robotics {Research}}, pp.\  132--157, Cham, 2022. Springer International Publishing.
\newblock ISBN 978-3-030-95459-8.
\newblock \doi{10.1007/978-3-030-95459-8_9}.

\bibitem[Michel et~al.(2004)Michel, Gold, and Scassellati]{michel_motion-based_2004}
P.~Michel, K.~Gold, and B.~Scassellati.
\newblock Motion-based robotic self-recognition.
\newblock In \emph{2004 {IEEE}/{RSJ} {International} {Conference} on {Intelligent} {Robots} and {Systems} ({IROS})}, volume~3, pp.\  2763--2768, September 2004.
\newblock \doi{10.1109/IROS.2004.1389827}.
\newblock URL \url{https://ieeexplore.ieee.org/abstract/document/1389827}.

\bibitem[Migimatsu \& Bohg(2022)Migimatsu and Bohg]{migimatsu_grounding_2022}
Toki Migimatsu and Jeannette Bohg.
\newblock Grounding {Predicates} through {Actions}.
\newblock In \emph{2022 {International} {Conference} on {Robotics} and {Automation} ({ICRA})}, pp.\  3498--3504, May 2022.
\newblock \doi{10.1109/ICRA46639.2022.9812016}.
\newblock URL \url{https://ieeexplore.ieee.org/abstract/document/9812016}.

\bibitem[Nasiriany et~al.(2022)Nasiriany, Liu, and Zhu]{nasiriany_augmenting_2022}
Soroush Nasiriany, Huihan Liu, and Yuke Zhu.
\newblock Augmenting {Reinforcement} {Learning} with {Behavior} {Primitives} for {Diverse} {Manipulation} {Tasks}.
\newblock In \emph{2022 {International} {Conference} on {Robotics} and {Automation} ({ICRA})}, pp.\  7477--7484, May 2022.
\newblock \doi{10.1109/ICRA46639.2022.9812140}.
\newblock URL \url{https://ieeexplore.ieee.org/abstract/document/9812140}.

\bibitem[Pan et~al.(2023)Pan, Okorn, Zhang, Eisner, and Held]{pan_tax-pose_2023}
Chuer Pan, Brian Okorn, Harry Zhang, Ben Eisner, and David Held.
\newblock {TAX}-{Pose}: {Task}-{Specific} {Cross}-{Pose} {Estimation} for {Robot} {Manipulation}.
\newblock In \emph{Proceedings of {The} 6th {Conference} on {Robot} {Learning}}, pp.\  1783--1792. PMLR, March 2023.
\newblock URL \url{https://proceedings.mlr.press/v205/pan23a.html}.

\bibitem[Park \& Levine(2026)Park and Levine]{park_mac-v2_2026}
Kwanyoung Park and Sergey Levine.
\newblock {MAC}-v2: {Long}-horizon model-based value expansion from pixels, November 2026.
\newblock URL \url{https://arxiv.org/abs/2611.07245v1}.

\bibitem[Park et~al.(2023)Park, Ghosh, Eysenbach, and Levine]{park_hiql_2023}
Seohong Park, Dibya Ghosh, Benjamin Eysenbach, and Sergey Levine.
\newblock {HIQL}: {Offline} {Goal}-{Conditioned} {RL} with {Latent} {States} as {Actions}.
\newblock In \emph{Advances in {Neural} {Information} {Processing} {Systems}}, volume~36, pp.\  34866--34891. Curran Associates, Inc., 2023.
\newblock \doi{10.52202/075280-1515}.
\newblock URL \url{https://proceedings.neurips.cc/paper_files/paper/2023/hash/6d7c4a0727e089ed6cdd3151cbe8d8ba-Abstract-Conference.html}.

\bibitem[Park et~al.(2025{\natexlab{a}})Park, Frans, Eysenbach, and Levine]{park_ogbench_2025}
Seohong Park, Kevin Frans, Benjamin Eysenbach, and Sergey Levine.
\newblock {OGBench}: {Benchmarking} {Offline} {Goal}-{Conditioned} {RL}.
\newblock \emph{International Conference on Learning Representations}, 2025:\penalty0 94937--94982, May 2025{\natexlab{a}}.
\newblock URL \url{https://proceedings.iclr.cc/paper_files/paper/2025/hash/ecd92623ac899357312aaa8915853699-Abstract-Conference.html}.

\bibitem[Park et~al.(2025{\natexlab{b}})Park, Frans, Mann, Eysenbach, Kumar, and Levine]{park_horizon_2025}
Seohong Park, Kevin Frans, Deepinder Mann, Benjamin Eysenbach, Aviral Kumar, and Sergey Levine.
\newblock Horizon {Reduction} {Makes} {RL} {Scalable}.
\newblock In \emph{Advances in {Neural} {Information} {Processing} {Systems}}, volume 38, Main Conference, pp.\  8350--8389. Curran Associates, Inc., 2025{\natexlab{b}}.
\newblock \doi{10.52202/085713-0284}.
\newblock URL \url{https://proceedings.neurips.cc/paper_files/paper/2025/hash/0c66099070429b9b49ad8bb19c740c22-Abstract-Conference.html}.

\bibitem[Qi et~al.(2025)Qi, Haramati, Daniel, Tamar, and Zhang]{qi_ec-diffuser_2025}
Carl Qi, Dan Haramati, Tal Daniel, Aviv Tamar, and Amy Zhang.
\newblock {EC}-{Diffuser}: {Multi}-{Object} {Manipulation} via {Entity}-{Centric} {Behavior} {Generation}.
\newblock In \emph{The Thirteenth International Conference on Learning Representations}, 2025.
\newblock URL \url{https://openreview.net/forum?id=o3pJU5QCtv}.

\bibitem[Schulman et~al.(2016)Schulman, Ho, Lee, and Abbeel]{schulman_learning_2016}
John Schulman, Jonathan Ho, Cameron Lee, and Pieter Abbeel.
\newblock Learning from {Demonstrations} {Through} the {Use} of {Non}-rigid {Registration}.
\newblock In Masayuki Inaba and Peter Corke (eds.), \emph{Robotics {Research}: {The} 16th {International} {Symposium} {ISRR}}, pp.\  339--354. Springer International Publishing, Cham, 2016.
\newblock ISBN 978-3-319-28872-7.
\newblock \doi{10.1007/978-3-319-28872-7_20}.
\newblock URL \url{https://doi.org/10.1007/978-3-319-28872-7_20}.

\bibitem[Shi et~al.(2023)Shi, Sharma, Zhao, and Finn]{shi_waypoint-based_2023}
Lucy~Xiaoyang Shi, Archit Sharma, Tony~Z. Zhao, and Chelsea Finn.
\newblock Waypoint-{Based} {Imitation} {Learning} for {Robotic} {Manipulation}, July 2023.
\newblock URL \url{http://arxiv.org/abs/2307.14326}.
\newblock arXiv:2307.14326 [cs.RO].

\bibitem[Shridhar et~al.(2023)Shridhar, Manuelli, and Fox]{shridhar_perceiver-actor_2023}
Mohit Shridhar, Lucas Manuelli, and Dieter Fox.
\newblock Perceiver-{Actor}: {A} {Multi}-{Task} {Transformer} for {Robotic} {Manipulation}.
\newblock In \emph{Proceedings of {The} 6th {Conference} on {Robot} {Learning}}, pp.\  785--799. PMLR, March 2023.
\newblock URL \url{https://proceedings.mlr.press/v205/shridhar23a.html}.

\bibitem[Simeonov et~al.(2022)Simeonov, Du, Tagliasacchi, Tenenbaum, Rodriguez, Agrawal, and Sitzmann]{simeonov_neural_2022}
Anthony Simeonov, Yilun Du, Andrea Tagliasacchi, Joshua~B. Tenenbaum, Alberto Rodriguez, Pulkit Agrawal, and Vincent Sitzmann.
\newblock Neural {Descriptor} {Fields}: {SE}(3)-{Equivariant} {Object} {Representations} for {Manipulation}.
\newblock In \emph{2022 {International} {Conference} on {Robotics} and {Automation} ({ICRA})}, pp.\  6394--6400, May 2022.
\newblock \doi{10.1109/ICRA46639.2022.9812146}.
\newblock URL \url{https://ieeexplore.ieee.org/abstract/document/9812146}.

\bibitem[Simeonov et~al.(2023)Simeonov, Goyal, Manuelli, Yen-Chen, Sarmiento, Rodriguez, Agrawal, and Fox]{simeonov_shelving_2023}
Anthony Simeonov, Ankit Goyal, Lucas Manuelli, Lin Yen-Chen, Alina Sarmiento, Alberto Rodriguez, Pulkit Agrawal, and Dieter Fox.
\newblock Shelving, {Stacking}, {Hanging}: {Relational} {Pose} {Diffusion} for {Multi}-modal {Rearrangement}, July 2023.
\newblock URL \url{http://arxiv.org/abs/2307.04751}.
\newblock arXiv:2307.04751 [cs.RO].

\bibitem[Wang et~al.(2026)Wang, Ouyang, Wu, Hong, Pan, Lu, Pan, Zhang, and Zheng]{wang_ssi-policy_2026}
Kaijun Wang, Zikai Ouyang, Xuping Wu, Jinyi Hong, Wei Pan, Haibo Lu, Jia Pan, Wei Zhang, and Linfang Zheng.
\newblock {SSI}-{Policy}: {Learning} {Structured} {Scene} {Interfaces} for {Vision}-{Language} {Robotic} {Manipulation}, June 2026.
\newblock URL \url{https://arxiv.org/abs/2606.26800v1}.

\bibitem[Wang et~al.(2023)Wang, Torralba, Isola, and Zhang]{wang_optimal_2023}
Tongzhou Wang, Antonio Torralba, Phillip Isola, and Amy Zhang.
\newblock Optimal {Goal}-{Reaching} {Reinforcement} {Learning} via {Quasimetric} {Learning}.
\newblock In \emph{Proceedings of the 40th {International} {Conference} on {Machine} {Learning}}, pp.\  36411--36430. PMLR, July 2023.
\newblock URL \url{https://proceedings.mlr.press/v202/wang23al.html}.

\bibitem[Yuan et~al.(2021)Yuan, Paxton, Desingh, and Fox]{yuan_sornet_2021}
Wentao Yuan, Chris Paxton, Karthik Desingh, and Dieter Fox.
\newblock {SORNet}: {Spatial} {Object}-{Centric} {Representations} for {Sequential} {Manipulation}, September 2021.
\newblock URL \url{https://arxiv.org/abs/2109.03891v3}.

\bibitem[Zaheer et~al.(2017)Zaheer, Kottur, Ravanbakhsh, Poczos, Salakhutdinov, and Smola]{zaheer_deep_2017}
Manzil Zaheer, Satwik Kottur, Siamak Ravanbakhsh, Barnabas Poczos, Russ~R Salakhutdinov, and Alexander Smola.
\newblock Deep {Sets}.
\newblock In \emph{Advances in {Neural} {Information} {Processing} {Systems}}, volume~30. Curran Associates, Inc., 2017.
\newblock URL \url{https://proceedings.neurips.cc/paper_files/paper/2017/hash/f22e4747da1aa27e363d86d40ff442fe-Abstract.html}.

\bibitem[Zeng et~al.(2021)Zeng, Florence, Tompson, Welker, Chien, Attarian, Armstrong, Krasin, Duong, Sindhwani, and Lee]{zeng_transporter_2021}
Andy Zeng, Pete Florence, Jonathan Tompson, Stefan Welker, Jonathan Chien, Maria Attarian, Travis Armstrong, Ivan Krasin, Dan Duong, Vikas Sindhwani, and Johnny Lee.
\newblock Transporter {Networks}: {Rearranging} the {Visual} {World} for {Robotic} {Manipulation}.
\newblock In \emph{Proceedings of the 2020 {Conference} on {Robot} {Learning}}, pp.\  726--747. PMLR, October 2021.
\newblock URL \url{https://proceedings.mlr.press/v155/zeng21a.html}.

\bibitem[Zhang et~al.(2026{\natexlab{a}})Zhang, Pfrommer, Pan, Matni, and Simchowitz]{zhang_action_2026}
Thomas~T. Zhang, Daniel Pfrommer, Chaoyi Pan, Nikolai Matni, and Max Simchowitz.
\newblock Action {Chunking} and {Data} {Augmentation} {Yield} {Exponential} {Improvements} in {Behavior} {Cloning} for {Continuous} {Spaces}.
\newblock \emph{International Conference on Learning Representations}, 2026:\penalty0 126689--126742, April 2026{\natexlab{a}}.
\newblock URL \url{https://proceedings.iclr.cc/paper_files/paper/2026/hash/cd96cb9a239c37b39dbf34f3f5a4c56f-Abstract-Conference.html}.

\bibitem[Zhang et~al.(2026{\natexlab{b}})Zhang, Terver, Rabbat, LeCun, and Balestriero]{zhang_h-jepa_2026}
Wancong Zhang, Basile Terver, Michael Rabbat, Yann LeCun, and Randall Balestriero.
\newblock H-{JEPA}: {End}-to-{End} {Learning} of {Hierarchical} {World} {Models} for {Visual} {Planning}, October 2026{\natexlab{b}}.
\newblock URL \url{https://arxiv.org/abs/2610.06805v2}.

\bibitem[Zhao et~al.(2023)Zhao, Kumar, Levine, and Finn]{zhao_learning_2023}
Tony~Z. Zhao, Vikash Kumar, Sergey Levine, and Chelsea Finn.
\newblock Learning {Fine}-{Grained} {Bimanual} {Manipulation} with {Low}-{Cost} {Hardware}, April 2023.
\newblock URL \url{http://arxiv.org/abs/2304.13705}.
\newblock arXiv:2304.13705 [cs.RO].

\bibitem[Zhou et~al.(2024)Zhou, Pan, LeCun, and Pinto]{zhou_dino-wm_2024}
Gaoyue Zhou, Hengkai Pan, Yann LeCun, and Lerrel Pinto.
\newblock {DINO}-{WM}: {World} {Models} on {Pre}-trained {Visual} {Features} enable {Zero}-shot {Planning}, November 2024.
\newblock URL \url{https://arxiv.org/abs/2411.04983v2}.

\bibitem[Zhou \& Kao(2025)Zhou and Kao]{zhou_flattening_2025}
John Zhou and Jonathan Kao.
\newblock Flattening {Hierarchies} with {Policy} {Bootstrapping}.
\newblock In \emph{Advances in {Neural} {Information} {Processing} {Systems}}, volume 38, Main Conference, pp.\  82975--83007. Curran Associates, Inc., 2025.
\newblock \doi{10.52202/085713-2781}.
\newblock URL \url{https://proceedings.neurips.cc/paper_files/paper/2025/hash/77af217d857e3a84e3249c727d903477-Abstract-Conference.html}.

\bibitem[Zhu et~al.(2023)Zhu, Joshi, Stone, and Zhu]{zhu_viola_2023}
Yifeng Zhu, Abhishek Joshi, Peter Stone, and Yuke Zhu.
\newblock {VIOLA}: {Imitation} {Learning} for {Vision}-{Based} {Manipulation} with {Object} {Proposal} {Priors}.
\newblock In \emph{Proceedings of {The} 6th {Conference} on {Robot} {Learning}}, pp.\  1199--1210. PMLR, March 2023.
\newblock URL \url{https://proceedings.mlr.press/v205/zhu23a/zhu23a.pdf}.

\end{thebibliography}
\bibliographystyle{prefab2027}

\newpage

\appendix

\section{Implementation Details of the Contact-Grounded Framework}
\label{app:framework_details}

In this section, we detail the specific mathematical formulations, network architectures, and training hyperparameters used to construct the contact-grounded interface evaluated in the main text.

\subsection{Relational Decoder Architectures}\label{appsubsec:decoderArchs}

To resolve the 3D depth and elevation (stacking) ambiguity inherent in a single 2D RGB crop, the contact-state readout must aggregate information across all $N$ visible entities in the scene. The input to the relational decoder is a set of visual entity descriptors $E = \{e_1, e_2, \dots, e_N\}$. 

To isolate the impact of relational context from specific neural capacity, we implemented two parameter-matched decoder variants, each constrained to $406,200$ trainable parameters and trained for $32,000$ updates. Both variants output to an identical Gaussian mixture head to model multimodal target distributions.

\textbf{Set-Attention Decoder:} 
This variant utilizes standard permutation-equivariant multi-head self-attention~\citep{lee_set_2019}. The updated descriptor for entity $i$ is computed by attending to all entities $j \in \{1, \dots, N\}$ in the scene, allowing the network to dynamically weight the relevance of obstructing or supporting objects.

\textbf{Pooled-Context MLP Decoder:} 
To test whether attention mechanisms are strictly necessary, this variant removes cross-entity attention entirely. Instead, it utilizes three equivariant residual layers. For an active entity $i$, the contextualized representation $h_i$ is formed by concatenating the active descriptor $e_i$ with the symmetric mean and max pooling of all \textit{other} entities in the scene:
\begin{equation}
    h_i = \text{MLP}\left( \left[ e_i \;\middle\|\; \frac{1}{N-1} \sum_{j \neq i} e_j \;\middle\|\; \max_{j \neq i} e_j \right] \right)
\end{equation}
This operation preserves permutation equivariance regarding the background entities while drastically simplifying the architectural complexity.

\textbf{Isolated Contact Readout (Ablation).} To test whether multi-entity scene context is truly required to resolve monocular stacking, we evaluate an Isolated Contact Readout. In this variant, the decoder processes the cropped visual features of an active entity $e_i$ entirely independently. All cross-entity attention and contextual pooling operations are removed, forcing the network to predict the 3D elevation and depth of object $i$ using only its own local 2D appearance.

\textbf{Unweighted Readout (Ablation).} To test the necessity of filtering corrupted play data, this variant disables the self-supervised 2D projection-consistency residual (Equation~\ref{eq:proj_residual}). All kinematically extracted source witnesses are weighted equally ($w_i = 1.0$), forcing the relational decoder to learn from noisy target releases where blocks may have fallen or shifted post-release.

\subsection{Contact-Aligned Play Trajectories, Generators, and Offset Rules} \label{appsubsec:traj_extr_rules}

\textbf{Play-Window Representation and Soft Witness Warping.} Passive play windows are extracted without rewards, task labels, or simulator object poses from 15,003 Double and Triple Cube trajectories (8,549 Double and 6,454 Triple, reused unchanged for Native Single transfer) and 15,061 articulated Scene trajectories (Appendix~\ref{app:foundation_modules}). Each window is resampled into 64 uniform readings of end-effector XYZ and continuous finger aperture. At decision time, a query encodes relative robot start, contact displacement, position, and contact heights. Given a proposed 64-step trajectory and its source or predicted anchors, soft witness warping translates each XYZ sample by the weighted mean shift of the current start and two inferred 3D contact anchors, using inverse fourth-power distance weights proportional to $(5\text{~mm} + d)^{-4}$ where $d$ is the Euclidean distance to each anchor. A three-sample median filter on predicted aperture followed by a 0.4 threshold sets open and close transitions. Curve simplification at 9~mm perpendicular error preserves both sides of every aperture switch, yielding variable-length trajectories (13 to 16 median waypoints across soft Cube generators, ranging from 9 to 23 waypoints on individual runs, and 9 to 15 median waypoints across Scene mechanisms). On Cube, co-motion verification triggers after 60~mm of closed-hand travel from pickup and visual holding is permitted once no closed-hand waypoints remain, replacing fixed waypoint indices. All four interface constants (the 0.4 gripper-closure threshold, the 12~mm and 3 to 12 command tracker schedule matching the neural tracker, the 5~mm warp regularizer, and the 9~mm simplification tolerance) are fixed once from the robot controller specification and Cube development worlds, then held identical without retuning across Bank~A, Bank~B, Native Cube, and Scene evaluations.

\textbf{Trajectory Generators and Structural Controls.}
All soft-warped generators share the identical play-window representation, inverse fourth-power warping, aperture decoding, and 9~mm simplification, and are executed by a fixed-gain proportional tracker with no trainable parameters (12~mm reaching tolerance, 3 to 12 commands per waypoint, 0.05~m translation scale, and 0.3~rad yaw scale).

\begin{enumerate}
    \item \textbf{Exact Soft $k$-NN.} Retrieves the 31 nearest passive play windows in absolute workspace XYZ, applies soft witness warping to each neighbor, and takes the coordinatewise median XYZ and aperture curve (29.89~MB on Cube including metadata and 29.40~MB of indexed arrays on Scene, with 1.56~ms and 1.25~ms median online query latency).
    
    \item \textbf{Compact e-means Prototypes ($K=256$).} Clusters the query space offline via e-means~\citep{bessa_e-means_2026} into 256 cluster-median 64-sample prototypes in absolute workspace XYZ (0.50~MB, zero dead clusters, 0.113~s Cube and 0.115~s Scene CPU fit versus 0.346~s and 0.150~s for Lloyd $k$-means++). At inference, the top four prototypes are softly warped and blended (0.51~ms Cube and 0.41~ms Scene median query time). Closed-loop Lloyd $k$-means++ is evaluated identically on Bank~B as a clustering control.
    
    \item \textbf{Endpoint-Prediction Conditional Flow.} A 160,638-parameter neural flow model trained for 20,000 updates at batch size 256 to predict 258 targets (64 XYZ readings in the first-contact-relative frame $(\text{XYZ} - c_1)/0.1$, 64 aperture readings, and two normalized witness times), integrating 16 proposals over 16 Euler steps and executing the medoid. On bimodal Scene apertures, direct velocity prediction with 180 hidden channels left orthogonal noise and produced 92.38\% invalid source aperture profiles before rollouts, whereas same-budget endpoint prediction (equivalent to $(1-t)^2$-weighted velocity loss) reduced invalid profiles to 1.56\% on Scene and 1.56\% to 1.95\% on Cube.
    
    \item \textbf{Multi-Output ExtraTrees.} A classical 128-tree regressor trained on the exact same 258 targets (1.37\% invalid source profiles on Cube) and decoded with identical soft warping and simplification.
    
    \item \textbf{Structural Controls.} \textit{Start Translation Only (Start-Only)} retains all conditioning inputs and removes contact warping. For exact $k$-NN and e-means, it translates each of the 31 retrieved neighbors or top four absolute-XYZ prototypes by its own start offset before taking coordinatewise medians. For the two first-contact-relative regressors, it decodes the curve as $\text{XYZ} = 0.1 \cdot \text{pred} + c_1^{\text{new}}$ and adds $s_{\text{new}} - p_0$ to every sample, where $c_1^{\text{new}}$ is the requested first contact, $s_{\text{new}}$ is the requested robot start, and $p_0$ is the decoded first sample. \textit{Raw-Decoded (Raw)} executes $\text{XYZ} = 0.1 \cdot \text{pred} + c_1^{\text{new}}$ directly for the two regressors with neither start translation nor contact warping. Both controls omit hard snapping, use predicted witness times only for diagnostics, and keep the same workspace clipping, 0.4 aperture filter, and 9~mm curve simplification, with no start waypoint inserted so the proportional tracker moves directly to the first simplified waypoint. \textit{Hard Switch Snapping (Clamped)} adds hard snapping of the two XYZ waypoints adjacent to each 0.4 aperture transition directly onto the nearest inferred contact witness. \textit{Rigid Six-Phase Template (Fixed Keyframes)} applies Cartesian interpolation across 16 fixed waypoints with $+0.10$~m vertical clearance (capped at 0.32~m) and fixed closed-finger waypoints 5 to 11.
\end{enumerate}

\textbf{Temporal Offset Protocol.}
To measure sensitivity to supervision timing on the soft play-path interface (Figure~\ref{fig:4}), we shift all 64 sampled XYZ and aperture target indices by $\Delta t \in \{-10, -5, 0, +5, +10\}$ control steps, clipping only at episode boundaries while keeping query keys, neighbor identities, and original measured witnesses fixed for retrieval and soft deformation.

\textbf{Fixed-Phase 16-Waypoint Comparators.}
To test whether fixed pick-and-place schedules or low-level neural tracker capacity explain multi-stage performance, our matched-schedule, Bank~A temporal-extraction, and neural sensor-robustness controls (Appendix Tables~\ref{tab:v44_factorial}, \ref{tab:motor_and_2d_contrasts}, \ref{tab:per_family}, \ref{tab:native_stability}, and \ref{tab:robustness}) evaluate a contact-clamped 16-waypoint interface. Under this fixed-phase interface, start, pick, and place waypoints are clamped to decoded 3D anchors with fixed closed-finger commands on waypoints 5 to 11. Three generators share identical 16-waypoint inputs and outputs, namely a 160,816-parameter Conditional Path Flow model trained for 20,000 updates at batch size 256, a 128-tree Multi-Output Path ExtraTrees regressor, and Direct Keyframe Execution using Cartesian interpolation with $+0.10$~m height clearance capped at 0.32~m. For the Bank~A $3 \times 2$ temporal-extraction factorial (Appendix Table~\ref{tab:v44_factorial}), 16-waypoint training targets are extracted from passive play under three rules while preserving clamped endpoints and waypoints 5 to 11 closed. \textit{Clock-Window} samples 16 waypoints uniformly across a fixed-duration interaction window, \textit{Command-Onset} anchors backward from the gripper-close command step, and \textit{Measured-Closure} anchors strictly to measured physical finger arrest.

\subsection{Transaction Ordering and Visual Stopping}\label{appsubsec:transOrder_visStop}

\textbf{Transaction Selection (RCD vs. Active Hierarchy):}
On cubes, the high-level Conditional Consequence Selector scores discrete candidate transactions (Object A to Target B) for physical stability before execution. We evaluate two selection mechanisms:
\begin{enumerate}
    \item \textbf{192-Trace Active Selector (Ours):} A supervised selector trained on offline play data augmented with 192 autonomous neural intervention traces, allowing it to explicitly learn the physical consequences (e.g., block toppling) of incorrect transaction ordering.
    \item \textbf{RCD-Inspired Source-Density Selector (Ablation):} A purely passive, 0-intervention offline baseline. Inspired by Refining Compositional Diffusion (RCD)~\citep{lee_refining_2026}, this selector ranks candidate transactions based strictly on their diffusion reconstruction density within the offline training distribution, avoiding active data collection.
\end{enumerate}

\textbf{Ray-Consistent Visual Completion Stopping:}
On cubes, to determine when a macro-transaction is complete, and the robot should advance to the next goal, we evaluate two completion criteria:
\begin{enumerate}
    \item \textbf{2D Visual-Mask Completion (Ablation):} The transaction stops when the 2D visual mask of the manipulated object aligns with the 2D visual mask of the target goal. Because a 2D camera ray confounds depth and elevation, this rule could in principle trigger false holds if an elevated object visually occludes a table target.
    

    \item \textbf{3D Decoded-Elevation Completion:} Couples the 2D visual-mask alignment with a learned 3D elevation consistency check between the current scene and goal image, intended to reject projective false holds (tested prospectively in Appendix~E).
    
\end{enumerate}

\subsection{Supporting Perception, Projection, Selector, and Tracker Modules}
\label{app:foundation_modules}

Below, we summarize the architectures, training objectives, and data budgets of the shared foundation modules held fixed across our controlled attribution ablations. The cube perception modules rely on static-background and color-clustering heuristics tailored to this controlled probe rather than open-world deployment.

\textbf{Static Background Subtraction and Robot Self-Recognition.}
The static background model $B$ is computed as the per-pixel RGB median across 600 Double-Cube play frames, defining foreground pixels via $\|I - B\|_2 > 6$ (8-bit RGB units). To separate robot-arm pixels (including OGBench's semi-transparent manipulator links) from passive objects without ground-truth masks, a 2.22M-parameter (2,218,192) self-recognition network maps 28 standardized robot encoder readings through an MLP ($28 \to 512 \to 64{\times}8{\times}8$) and a three-stage bilinear convolutional decoder to 16 per-pixel appearance-class logits. It is trained on 1,001,000 play frames using class-weighted pixel cross-entropy (AdamW, learning rate $3{\times}10^{-4}$, batch size 64, 12,000 updates). Held-out Brier skill (2,560 validation draws against an unconditional frequency map from 2,048 training draws) partitions appearance classes at the largest skill gap, designating low-predictability classes as passive objects.

\textbf{Appearance Clustering and Entity Representation.}
Appearance classes are obtained by fitting 16 $k$-means++ clusters in 4D appearance space $a = [c / (\|c\|_2 + 0.05),\, \operatorname{mean}(c)]$ (for $c \in [0,1]^3$) over 100,000 pixels from the 600 reference frames (50,000 uniform and 50,000 sampled proportionally to 10-step RGB change). Passive classes are merged via complete-link co-occurrence, retaining 8-connected foreground masks of 3--100 pixels and suppressing duplicates with $\text{IoU} \ge 0.9$. Each surviving entity is encoded by an 11D descriptor $e_i = [(u{-}32)/32,\, (v{-}32)/32,\, \log(1{+}A)/4,\, \bar{a}_{1:4},\, \sigma_u/5,\, \sigma_v/5,\, w/10,\, h/10]$ (normalized centroid, log-area, mean appearance, spatial spread, and bounding-box dimensions) and matched across current and goal images via Hungarian assignment (appearance distance $< 0.3$, abstaining from completion whenever components remain unmatched).

\textbf{Robot-to-Image Projection ($\Pi$) and Witness Weighting.}
The uncalibrated projection model $\Pi : \mathbb{R}^3 \to \mathbb{R}^2$ maps analytical FK end-effector coordinates to 2D image centroids $(u,v)$ via standardized degree-2 polynomial features and ridge regression ($\alpha = 1$) fitted inside RANSAC (32-sample hypotheses, 2~px inlier threshold, up to 500 trials) over 48,088 pick/release witness pairs from 24,044 training transactions (8,943 Single, 8,647 Double, 6,454 Triple). For Euclidean reprojection error $d = \|\Pi(x_i^{\text{FK}}) - p_{\text{visual},i}\|_2$ in pixels, Equation~\ref{eq:proj_residual} is implemented as $w_i = \operatorname{clip}(\exp(-\frac{1}{2}(d/\sigma)^2),\, 0.001,\, 1)$ with $\sigma = 2$~px ($\beta = 0.125\ \mathrm{px}^{-2}$).

\textbf{Discrete Conditional Consequence Selector.}
The 1-step consequence scorer is a 256-tree ExtraTrees binary classifier (Gini criterion, minimum leaf size 4) taking nine geometric contact features $[p - t,\, o - t,\, p_z,\, t_z,\, o_z]$ for pick ($p$), target ($t$), and other-object ($o$) decoded estimates. Across 192 neural-tracker training intervention attempts, 190 yielded valid visual measurements and 85 satisfied the acquisition criterion (target motion $> 2$~px and pre-release projection error $< 4$~px) to train the conditional instability classifier, labeled strictly from observed RGB proxies (post-release target drift or collateral-object displacement $> 2$~px, using an appearance-augmented ridge projector with $\alpha = 10$). At inference, the planner selects candidate transaction sequences of length $M$ minimizing $\sum_{m=1}^{M} -\log(\operatorname{clip}(1 - \hat{p}_{\text{bad},m},\, 0.03,\, 1)) + 0.25 M$.

\textbf{0-Intervention RCD-Inspired Source-Density Selector (Ablation).}
To test how far passive play alone supports transaction ordering without the 192 active intervention traces, we replace the supervised selector with a denoising source-density scorer inspired by Refining Compositional Diffusion (RCD)~\citep{lee_refining_2026}. Trained exclusively on 8,647 passive Double-Cube transactions using the same standardized nine-dimensional contact feature vector $x = [p - t,\, o - t,\, p_z,\, t_z,\, o_z]$, a 19,081-parameter MLP ($10 \to 128 \to 128 \to 9$, SiLU activations) takes a noised feature vector and normalized diffusion step $\tau/255$ as input. Using $T = 256$ diffusion steps with a linear noise schedule from $10^{-4}$ to $0.02$, the network minimizes MSE on injected Gaussian noise (AdamW, learning rate $3\times 10^{-4}$, batch size 256, 10,000 updates). At inference, each candidate move (including clearance detours) is perturbed by the same eight shared Gaussian noise draws at fixed zero-based step $\tau = 102$ ($\bar{\alpha}_{102} = 0.65614$) and reconstructed in one denoising step to compute its mean squared reconstruction error $E$ across perturbations and feature dimensions. Candidate sequences of length $M$ are chosen by minimizing $\sum_{m=1}^{M} \log(1 + E_m / s) + 0.25M$, where $s$ is the median reconstruction error on 955 held-out passive transactions (floored at $10^{-4}$), prioritizing moves that lie in high-density regions of passive play.

\textbf{Neural Tracker (Command-Phase Executor).}
The frozen low-level neural tracker (5,131,809 parameters on Double; 5,987,120 on Single) fuses a four-frame spatial-correspondence CNN, robot encoder and Cartesian FK histories, and a waypoint MLP ($10 \to 256 \to 512$ encoding relative XYZ, $\sin/\cos$ relative yaw, gripper sign, and a 4-way motion mode) into a three-layer, 1,024-wide velocity MLP predicting $16{\times}5$ action chunks. Continued from a Cartesian-pretrained initialization on 1,001,000 play frames per domain (20,000 updates/domain, batch size 96, AdamW at $3{\times}10^{-5}$, weight decay $10^{-5}$, gradient clip 10, EMA 0.005), it minimizes phase-masked conditional flow-matching MSE against $a - \epsilon$. At execution, it places the current frame in the goal-image slot, integrates 16 proposals via 12 Euler steps, and executes the first action of the first-command medoid.


\textbf{General Interaction-Window Extraction on Articulated Scenes.} To extract variable interaction patterns beyond rigid pick-and-place, our Scene extractor processes all 1,001,000 RGB and robot-encoder frames across 1,000 \texttt{visual-scene-play-v0} training episodes without simulator mechanism states or task labels. Removing the cube-specific 25~mm upward-lift and all-hinge-arrest filters, it segments both open-close-open encoder crossings ($>0.4$) and closed-finger turn strokes verified by static-camera foreground RGB change, retaining 15,061 of 15,140 candidate windows. A separate post-hoc audit against recorded simulator mechanism states (used strictly for diagnostics and never for filtering) confirms that 12,306 of 12,357 single-change windows localize within 40~mm of the moving element across tabletop and displaced cubes (3,683 and 318 windows), drawer slides (1,075 open and 985 close), window slides (1,733 open and 1,737 close), and button presses (1,386 Button~0 and 1,440 Button~1). Over 99\% of cube and handle windows exhibit open-close-open profiles, whereas 97.6\% to 97.7\% of button windows are closed-finger presses.

\textbf{Self-Supervised Monocular Endpoint Regressor on Articulated Scenes.} To test monocular 3D grounding outside cubes, we train a 638,735-parameter CNN on the 15,061 passive Scene windows using only the precomputed static background model, frozen robot self-recognition (with training-only Brier weights), and weak FK supervision. Because no object or mechanism labels are available, a heuristic five-slot inventory is formed from passive FK statistics via a two-cluster duration split, dominant translation axis, and two spatial modes of closed-finger turns. Prior to validation, button-mode centers are refit on the densest 90\% of points by 32-neighbor radius to exclude sparse mid-air turns (retaining 1,438 and 1,496 press examples), while all windows remain in regression. As both buttons occupy fixed sites, low error on those two slots reflects static locations rather than visual localization or lock awareness. Each image endpoint supervises only its assigned slot, weighted by $\operatorname{clip}(\exp(-d^2/8), 0.001, 1)$ from a cross-fitted degree-2 RANSAC projection against repeated passive RGB change peaks in FK neighborhoods. Only $64 \times 64$ RGB enters the CNN at inference, without lock-status labels, fixing all 100,100 validation-frame predictions prior to scoring against held-out simulator states.

\section{Implementation Details of Mechanism Adaptations}
\label{appsec:MechAdapts}

To rigorously evaluate whether modern test-time execution mechanisms can overcome the limitations of end-to-end continuous policies, we adapt the core execution logic from ACT~\citep{zhao_learning_2023} and DVAC~\citep{feng_denoising_2026} onto our own flat Transformer Conditional Flow Matching backbone. By holding the 10.2M-parameter Transformer architecture, input sensor streams, and 3D contact-teacher supervision strictly constant across all flat baselines, we ensure that any differences in performance are exclusively attributable to the execution mechanisms themselves. Evaluating the original, unmodified codebases would introduce severe architectural and capacity confounds, making it impossible to isolate the effect of the execution rules.

\textbf{Baseline Backbones and External AWE Tuning.} Our matched flat baselines are 16-step Conditional Flow Matching action-chunk policies built on a 5.1M-parameter CNN and a 10.2M-parameter 6-layer Action Transformer. For external waypoint learning, we use AWE~\citep{shi_waypoint-based_2023} as our controlled two-level hierarchical BC baseline without discrete object ordering or completion loops. We integrate its official dynamic-programming waypoint extraction and next-waypoint relabeling algorithm to compress play trajectories into sparse 3D robot FK and gripper waypoints. We tune AWE across 720 development rollouts spanning CNN and Transformer backbones, 5, 10, and 20~mm extraction thresholds, and an interpolation-bound repair before freezing the selected configurations for evaluation with both the fixed-gain proportional tracker (8~mm tolerance, 2 to 4 commands per waypoint) and the frozen 5.13M neural tracker. These end-to-end cube baselines are omitted on Scene, where oracle anchors isolate motion execution.


\subsection{ACT-Style Temporal Ensembling}
Action Chunking with Transformers (ACT) mitigates compounding imitation errors by generating overlapping action chunks at every time step and averaging them. Crucially, ACT weights older predictions higher than newer predictions to heavily damp high-frequency oscillation. To isolate this effect, we apply exponential temporal ensembling directly to the 16-step action chunks generated by our Flow Matching Transformer.

Let $a_t^{(i)}$ be the predicted motor command for current execution step $t$, which was generated by the policy during a previous time step $i$. The ensembled action $\hat{a}_t$ executed by the robot is the weighted average of all overlapping predictions for step $t$:

\begin{equation}
    \hat{a}_{t} = \frac{\sum_{i=t-k+1}^{t} a_{t}^{(i)} \exp\bigl(-m \cdot (i - (t - k + 1))\bigr)}{\sum_{i=t-k+1}^{t} \exp\bigl(-m \cdot (i - (t - k + 1))\bigr)}
\end{equation}


where the decay rate $m > 0$ ensures that older predictions (where $i$ is closer to $t-k+1$) receive exponentially higher weight, effectively smoothing the trajectory. By transplanting this aggregation rule onto our shared Flow Matching backbone, we explicitly test whether overlapping chunk smoothing resolves multi-stage manipulation failures without conflating the result with CVAE latent sampling.

\subsection{DVAC-Style Denoising-Variance Adaptive Chunking}

Denoising-Variance Adaptive Chunking (DVAC) dynamically truncates the execution of an action chunk by measuring uncertainty directly from the diffusion/flow generation process. Rather than executing a fixed chunk length, DVAC computes the variance of the predicted actions across the final $L$ denoising iterations, and executes only the low-variance prefix bounded by $[N_{\min}, N_{\max}]$.

Let $\sigma^2(t+k)$ represent the variance of the generated future action at index $t+k$ across the final $L$ denoising steps. The adaptive chunking rule executes a prefix of length $N$, where $N$ is the maximum index such that the variance remains below a rolling threshold defined by the historical mean $\mu_{\text{roll}}$ and standard deviation $\sigma_{\text{roll}}$:
\begin{equation}
    N = \max \left( \{N_{\min}\} \cup \left\{ n \in [N_{\min}, N_{\max}] \;\middle|\; \forall k \le n, \; \sigma^2(t+k) \le \mu_{\text{roll}} + c \cdot \sigma_{\text{roll}} \right\} \right)
\end{equation}
where $c$ is a tuned sensitivity hyperparameter. The policy executes actions up to step $t+N$ and then triggers an early replan. Applying this variance-thresholding logic to our Flow backbone allows us to answer whether adaptive replanning frequency alone can solve sequential multi-object ordering (such as swapping two cubes), or if contact-anchored execution and discrete ordering remain structurally necessary.

\section{Exploratory Study: The Boundaries of Open-Loop Planning} 
\label{app:exploratory_wm}


On cubes, while our high-level Conditional Consequence Selector supports 1-step transaction scoring (taking a multi-object scene and a proposed move to predict physical instability before the robot moves), we encountered limits when attempting to scale this approach into multi-step open-loop imagination.

To investigate whether a fully abstract transaction model could improve long-horizon planning, we conducted an exploratory study prior to our main evaluation. We trained a depth-3 abstract transaction world model designed to predict the resulting visual-spatial state of the environment after a sequence of discrete object transactions.

\textbf{Setup and Execution.} We integrated this predictive model into a Model Predictive Control (MPC) tree search algorithm. Given a 2D goal image and the current scene context, the model simulated candidate sequences of transactions up to depth 3, generating hundreds of thousands of imagined intermediate endpoints. The sequence that minimized the predicted latent distance to the goal was selected, and the first transaction of that sequence was executed by the downstream fixed-phase neural tracker.


\textbf{Results and Failure Modes.} Despite generating $413,270$ rollout queries during search, the depth-3 open-loop imagination failed to improve decision-making over the greedy 1-step Conditional Consequence Selector. On a controlled development set of 24 complex tasks, the 1-step selector achieved 24/24 stable completions, whereas the depth-3 transaction world model degraded to 20/24 with higher physical instability (e.g., dropped objects and unintended collisions during the approach phase).

\textbf{Conclusion.} Although this 24-task development probe is small, the observed drops reflect how unmodeled grasping micro-slips and post-release momentum can compound across imagined steps, leaving depth-2 and depth-3 states misaligned with reality. These results suggest that while discrete state abstraction works well for 1-step consequence scoring on cubes, multi-step execution still benefits from closed-loop visual regrounding after each physical interaction.


\begin{table}[t]
\centering
\caption{Reported Literature Performance on OGBench vs. Our Controlled Attribution}
\label{tab:literature_context}
{%
\footnotesize 
\setlength{\tabcolsep}{4pt}
\begin{tabular}{llcccc}
\toprule
\textbf{Method / Paper} & \textbf{Paradigm} & \textbf{Input Modality} & \textbf{Single} & \textbf{Double} & \textbf{Triple} \\
\midrule
\multicolumn{6}{l}{\textit{Native / Ever (First 40mm hit): Reward-Free Imitation \& Flat Offline RL~\citep{park_ogbench_2025}}} \\
GCBC & Flat Imitation & $64{\times}64$ RGB & 5 $\pm$ 1\% & 1 $\pm$ 1\% & 15 $\pm$ 2\%* \\
GCIVL & Flat Offline RL ($V$) & $64{\times}64$ RGB & 60 $\pm$ 5\% & 10 $\pm$ 2\% & 14 $\pm$ 2\%* \\
GCIQL & Flat Offline RL ($Q$) & $64{\times}64$ RGB & 30 $\pm$ 5\% & 1 $\pm$ 1\% & 15 $\pm$ 1\%* \\
QRL & Quasimetric RL & $64{\times}64$ RGB & 41 $\pm$ 15\% & 5 $\pm$ 0\% & 16 $\pm$ 1\%* \\
CRL & Contrastive RL & $64{\times}64$ RGB & 31 $\pm$ 15\% & 2 $\pm$ 1\% & 17 $\pm$ 2\%* \\
\midrule
\multicolumn{6}{l}{\textit{Native / Ever (First 40mm hit): Hierarchical \& World Model Methods (Respective Papers)}} \\
HIQL~\citep{park_hiql_2023} & Hierarchical RL & $64{\times}64$ RGB & 89 $\pm$ 0\% & 39 $\pm$ 2\% & 21 $\pm$ 0\% \\
RIS~\citep{zhou_flattening_2025} & Subgoal RL & $64{\times}64$ RGB & 63 $\pm$ 37\% & 28 $\pm$ 6\% & 18 $\pm$ 1\% \\
SAW~\citep{zhou_flattening_2025} & Policy Bootstrapping & $64{\times}64$ RGB & 88 $\pm$ 3\% & 40 $\pm$ 3\% & 20 $\pm$ 1\% \\
OTA~\citep{ahn_option-aware_2025} & Option-Value HRL & $64{\times}64$ RGB & -- & 65 $\pm$ 2\% & -- \\
QHyer~\citep{lei_qhyer_2026} & Hybrid Q-Transformer & $64{\times}64$ RGB & -- & $9\pm2\%$ & -- \\
DAGR~\citep{lei_dagr_2026} & State-Cond.\ Goal Repr. & $64{\times}64$ RGB & $58\pm5\%$ & $9\pm2\%$ & -- \\
VPFlow~\citep{hu_vpflow_2026} & Value-Pred.\ Planning & $64{\times}64$ RGB & -- & -- & $20.0\%$ \\
\midrule
\multicolumn{6}{l}{\textit{Native / Ever (First 40mm hit): Privileged State RL~\citep{park_ogbench_2025,zhou_flattening_2025}}} \\
GCIQL & Flat Offline RL ($Q$) & GT 3D Poses & 68 $\pm$ 6\% & 40 $\pm$ 5\% & 3 $\pm$ 1\% \\
SAW & Policy Bootstrapping & GT 3D Poses & 72 $\pm$ 5\% & 40 $\pm$ 7\% & 3 $\pm$ 1\% \\
\midrule
\multicolumn{6}{l}{\textbf{Our Controlled Evaluations — Native / Ever (First 40mm hit)}} \\
Flat Transformer (10.2M) & Flow Action-Chunk & $64{\times}64$ RGB + FK & $\sim$100\% & 60.7\% & 12.0\%$^\dagger$ \\
Tuned AWE (Neural) & Robot-Waypoint & $64{\times}64$ RGB + FK & $\sim$100\% & 53.3\% & 20.7\% \\
\textbf{Contact Hierarchy (Keyframes)} & \textbf{Object-Contact Tx.} & $64{\times}64$ RGB + FK & $\sim$100\% & \textbf{82.7\%} & \textbf{69.3\%} \\
\textbf{Contact Hierarchy (Flow)} & \textbf{Object-Contact Tx.} & $64{\times}64$ RGB + FK & $\sim$100\% & \textbf{92.0\%} & \textbf{74.0\%} \\
\textbf{Contact Hierarchy (Clock Trees)} & \textbf{Object-Contact Tx.} & $64{\times}64$ RGB + FK & $\sim$100\% & \textbf{91.3\%} & \textbf{67.3\%} \\
\textbf{Soft Play (Exact $k$-NN)} & \textbf{Contact-Aligned} & $64{\times}64$ RGB + FK & $\sim$100\% & \textbf{94.7\%} & \textbf{76.7\%} \\
\textbf{Clustered Play (e-means)} & \textbf{Contact-Aligned} & $64{\times}64$ RGB + FK & $\sim$100\% & \textbf{94.0\%} & \textbf{73.3\%} \\
\midrule
\multicolumn{6}{l}{\textbf{Our Controlled Evaluations — Strict Post-Release (Procedural Bank~B \& Native Triple Ext.)}} \\
Flat Transformer (10.2M) & Flow Action-Chunk & $64{\times}64$ RGB + FK & 93.3\% & 38.0\% & 8.0\%$^\dagger$ \\
Tuned AWE (Neural) & Robot-Waypoint & $64{\times}64$ RGB + FK & 96.7\% & 40.0\% & 18.7\% \\
\textbf{Contact Hierarchy (Keyframes)} & \textbf{Object-Contact Tx.} & $64{\times}64$ RGB + FK & 100\% & \textbf{75.3\%} & \textbf{66.7\%} \\
\textbf{Contact Hierarchy (Flow)} & \textbf{Object-Contact Tx.} & $64{\times}64$ RGB + FK & 100\% & \textbf{79.3\%} & \textbf{71.3\%} \\
\textbf{Contact Hierarchy (Clock Trees)} & \textbf{Object-Contact Tx.} & $64{\times}64$ RGB + FK & 100\% & \textbf{81.3\%} & \textbf{63.3\%} \\
\textbf{Soft Play (Exact $k$-NN)} & \textbf{Contact-Aligned} & $64{\times}64$ RGB + FK & 100\% & \textbf{86.7\%} & \textbf{72.7\%} \\
\textbf{Clustered Play (e-means)} & \textbf{Contact-Aligned} & $64{\times}64$ RGB + FK & 100\% & \textbf{88.0\%} & \textbf{69.3\%} \\
\bottomrule
\multicolumn{6}{p{0.98\linewidth}}{\footnotesize \textit{Note:} $^*$In OGBench \texttt{visual-cube-triple-play-v0}~\citep{park_ogbench_2025}, one of the five evaluation tasks (20\% of trials) requires moving only a single cube while the remaining two start at their goals, enabling single-cube policies to achieve 14\%--20\% without solving multi-object coordination (cf.\ Table~\ref{tab:per_family}). In the Strict Post-Release block, \textit{Single} reports Procedural Bank~B Single Released (30 trials), \textit{Double} reports the 50-task Procedural Bank~B aggregate Released score (150 trials), and \textit{Triple} reports full-budget Native Triple Extension Released (150 trials). $^\dagger$Evaluated zero-shot from Double-Cube checkpoints. Contact Hierarchy rows use the fixed-phase 16-waypoint neural tracker, whereas Soft Play and Clustered Play use the matched 12/3--12 proportional tracker.}
\end{tabular}%
}
\end{table}


\section{Extended OGBench Literature Context}
\label{app:literature_context}

For completeness and broader context, Table~\ref{tab:literature_context} aggregates reported performance from recent literature on the OGBench visual manipulation suite. In the standard reward-free visual play setting~\citep{park_ogbench_2025}, flat goal-conditioned behavioral cloning (GCBC~\citep{lynch_learning_2020}) and flat offline RL baselines such as GCIVL~\citep{park_hiql_2023}, GCIQL~\citep{kostrikov_offline_2021}, QRL~\citep{wang_optimal_2023}, and CRL~\citep{eysenbach_contrastive_2022} score only 1\% to 10\% on Double-Cube play. Recent single-task offline RL and world-model methods such as Adaptive Q-Chunking~\citep{gireesh_adaptive_2026} and MAC-v2~\citep{park_mac-v2_2026} achieve substantially higher scores on visual OGBench, but they train with task-specific external rewards rather than reward-free goal-conditioned play and are therefore excluded from Table~\ref{tab:literature_context}.

A parallel line of reward-free latent world models plans step-by-step over learned visual embeddings, including DINO-WM~\citep{zhou_dino-wm_2024}, LeWM~\citep{maes_leworldmodel_2026}, V-JEPA~2~\citep{assran_v-jepa_2025}, and WARP-JEPA~\citep{li_warp-jepa_2026}. Continuous latent rollouts remain fragile over multi-stage manipulation horizons where contact friction and object release are hard to predict. While H-JEPA~\citep{zhang_h-jepa_2026} mitigates horizon length via fixed-stride subsampling, it reports non-monotonic gains with deeper hierarchies on short-horizon manipulation and notes variable-duration segments as an open direction. Consistent with our exploratory open-loop study in Appendix~\ref{app:exploratory_wm}, these findings motivate discrete contact-grounded state abstractions paired with closed-loop visual regrounding after each interaction.


We separate these literature-reported numbers from Table~\ref{tab:baselines} because the evaluation protocols differ. Prior studies report the standard OGBench Native first-hit metric, which stops on the first transient 40~mm goal hit and can mask hovering without release, whereas our main results enforce the post-robot-withdrawal protocol defined in Section~\ref{sec:exp_protocol}.


To place our runs on the same stopping metric used in prior work, the bottom section of Table~\ref{tab:literature_context} reports our controlled evaluations under the Native / Ever (first 40~mm hit) metric alongside our strict post-release metric. Note that visual HIQL, RIS, SAW, and OTA are reward-free offline GCRL methods trained via TD value learning over hindsight sparse rewards (with separate privileged-state results explicitly grouped under \textit{GT 3D Poses}). Note also that training protocols differ across papers. While the original OGBench study reports HIQL~\citep{park_hiql_2023} at 39\% and SAW~\citep{zhou_flattening_2025} at 40\% on Double-Cube, the OTA study evaluates its own retrained HIQL baseline at 59\% versus OTA~\citep{ahn_option-aware_2025} at 65\%. Our controlled evaluations instead operate without TD value learning while supplying analytical robot FK alongside $64 \times 64$ RGB observations, and our contact-grounded variants pair that contract with discrete object-level ordering, completion checking, and (for the active selector) 192 intervention traces. Table~\ref{tab:literature_context} is therefore provided to situate benchmark difficulty across paradigms rather than as a direct leaderboard ranking.


\textbf{Scope of Hierarchical Comparators.} Within our controlled imitation-learning contract ($64 \times 64$ RGB plus analytical FK without rewards or TD value learning), tuned AWE serves as our two-level hierarchical BC baseline by predicting sparse 3D FK robot-waypoint subgoals at the high level and tracking them at the low level. Unlike our contact-grounded interface, AWE operates without discrete object-level ordering, Hungarian entity matching, or a completion and retry loop. Published hierarchical offline GCRL methods in Table~\ref{tab:literature_context} (such as HIQL, RIS, SAW, and OTA) are not apples-to-apples comparators because they train with TD value learning and report RGB-only Native first-hit scores rather than post-robot-withdrawal stability (even privileged-state GCIQL and SAW given ground-truth 3D poses reach 40\% on Double and 3\% on Triple). Likewise, prior latent and object-centric world models (such as WorldDP~\citep{goswami_unifying_2026} on modified OGBench tasks) are not re-evaluated under our withdrawal probe. Training and tuning a separate latent-subgoal hierarchical BC policy, an RGB-plus-FK hierarchical offline RL baseline, or an object-centric world model across subgoal horizons and fusion designs falls outside the scope of this study, because under-tuned auxiliary designs would confound the attribution.


\section{Extended Cube Ablations, Fairness, and Sensor Audits}\label{app:GiveMeAName}


This appendix provides the full empirical breakdowns, and statistical contrasts referenced in Section~\ref{sec:experiments} and Section~\ref{sec:limitations}. All evaluations use three paired composite fits across 50 locked worlds ($n = 150$ trials per method) unless noted otherwise, with two-sided world-cluster sign-flip permutation tests (100,000 draws) and Holm-Bonferroni correction applied within each pre-registered comparison family. Paired 95\% confidence intervals use 20,000 world-cluster bootstrap draws. Non-significant contrasts with confidence intervals spanning zero do not establish formal equivalence. Because the three composite fits pair independent readout and path-generator seeds with shared pretrained perception, tracker, and selector modules, these intervals measure composite pipeline variance rather than three wholly independent end-to-end pretraining runs.

Cube evaluations use \texttt{visual-cube-single-play-v0} (200 steps), \texttt{visual-cube-double-play-v0} (500 steps), and \texttt{visual-cube-triple-play-v0} (1,000 steps). Both continuous procedural banks contain 10 Single-Cube, 15 Double Placement, 10 Swap, and 15 Stack tasks with continuously sampled reachable-table targets (500 autonomous plus 50 withdrawal steps). The Scene motion-interface study evaluates \texttt{open}, \texttt{unlock\_and\_lock}, and \texttt{rearrange\_medium} (750 autonomous plus 50 withdrawal steps).

\begin{table}[t]
\centering
\caption{Command-State Discrepancy Across Uncurated Play Corpora}
\label{tab:lag_stats}
{%
\small
\setlength{\tabcolsep}{5pt}
\begin{tabular}{llccc}
\toprule
\textbf{Corpus} & \textbf{Contact Proxy} & \textbf{Evaluated} & \textbf{Temporal Lag (Steps)} & \textbf{Spatial Lag (FK mm)} \\
 & & \textbf{Events} & Median / Mean & Median / Mean \\
\midrule
Double-Cube & Encoder Thresh. (>.4) & 11,317 & 2.00 / 1.63 & 3.49 / 4.61 \\
Double-Cube & Arrest Proxy & 10,765 & 3.00 / 3.17 & 4.50 / 5.32 \\
Double-Cube & All-Hinge Arrest & 10,717 & \textbf{4.00} / 3.87 & \textbf{4.81} / 6.22 \\
\midrule
Triple-Cube & Encoder Thresh. (>.4) & 33,849 & 2.00 / 1.67 & 3.52 / 5.01 \\
Triple-Cube & Arrest Proxy & 32,006 & 3.00 / 3.25 & 4.60 / 6.17 \\
Triple-Cube & All-Hinge Arrest & 31,846 & \textbf{4.00} / 4.01 & \textbf{4.94} / 7.27 \\
\bottomrule
\end{tabular}%
}
\end{table}


\subsection{Command-State Lag and External Waypoint Timing Audits}
\label{app:lag_and_awe}

To quantify the discrepancy between intended gripper commands and physical finger contact in uncurated play, Table~\ref{tab:lag_stats} measures temporal and Euclidean forward-kinematics (FK) spatial lags from absolute gripper-close command onset to three progressively stricter physical proxies: the lightweight \textit{Encoder Threshold} ($>0.4$ aperture fraction), the \textit{Arrest Proxy} (driver stationarity across three consecutive transitions), and \textit{All-Hinge Arrest} (all eight finger-linkage hinges stationary against object geometry). Across 45,000+ eligible closing events in Double-Cube and Triple-Cube play, physical arrest lags absolute command onset by a median of 2--4 commands (3.5--4.9~mm Euclidean FK displacement). Under the alternative relative-positive action-onset convention (last positive gripper sign change), median displacement to the encoder threshold reaches 20.9~mm (5 commands).

To test whether this command-state lag explains the failure of external waypoint imitation, we re-extracted literal AWE~\citep{shi_waypoint-based_2023} gripper transitions using both our measured encoder-threshold proxy and a fixed $+4$-command delay shift. A source-only label-dose audit confirms that these modifications materially alter supervision. Prior to hindsight-goal clipping, roughly 35\% of encoder-aligned labels and 39\% of delayed labels change, shifting mean all-frame robot waypoints by 7.4~mm and 9.5~mm. Nevertheless, on Procedural Bank~B neither alignment rescues AWE with the neural tracker relative to its contemporaneous standard rerun (46/150 Primary and 62/150 Released). Encoder-aligned AWE reaches 49/150 Primary and 63/150 Released ($\Delta = +0.7$~pp, $p_{\text{Holm}} = 1.0$), and the $+4$-command delayed shift reaches 40/150 Primary and 58/150 Released ($\Delta = -2.7$~pp, $p_{\text{Holm}} = 1.0$). AWE with the proportional tracker and Native Double and Triple evaluations show the same pattern, with no alignment contrast surviving Holm correction ($p_{\text{Holm}} \ge 0.748$). Robot-centric waypoint compression therefore fails primarily because it lacks explicit object binding and relational 3D target decoding.

\begin{table}[t]
\centering
\caption{Full Internal Component Ablations on Procedural Bank A (150 Trials Each, Fixed-Phase 16-Waypoint Interface)}
\label{tab:v44_factorial}
{%
\small
\setlength{\tabcolsep}{4pt}
\begin{tabular}{llcccc}
\toprule
\textbf{Ablation Group / Variant} & \textbf{Primary} & \textbf{Released} & \textbf{Stack} & \textbf{$\Delta$ vs. Anchor} & \textbf{Holm $p$} \\
 & & \textbf{(Mean $\pm$ SD)} & \textbf{(/45)} & & \\
\midrule
\multicolumn{6}{l}{\textit{Reference Anchor (Contact-Clamped Hierarchy)}} \\
Measured Flow (3D Stop, Weighted) & 80.0\% & 84.0 $\pm$ 9.2\% & 30 & -- & -- \\
\midrule
\multicolumn{6}{l}{\textit{$3 \times 2$ Temporal-XYZ Factorial \& Keyframe Bridge}} \\
Clock-Window Flow & 74.7\% & 75.3 $\pm$ 3.1\% & 23 & $-8.7$ pp & 0.060 \\
Command-Onset Flow & 80.0\% & 82.7 $\pm$ 4.2\% & 31 & $-1.3$ pp & 1.000 \\
Clock-Window ExtraTrees (128) & \textbf{85.3\%} & \textbf{88.0 $\pm$ 2.0\%} & 31 & $+4.0$ pp & -- \\
Command-Onset ExtraTrees (128) & 75.3\% & 76.7 $\pm$ 1.2\% & 23 & $-7.3$ pp & -- \\
Measured-Closure ExtraTrees (128) & 76.0\% & 79.3 $\pm$ 3.1\% & 25 & $-4.7$ pp & 0.922 \\
Direct Keyframe Execution & 76.7\% & 78.0 $\pm$ 5.3\% & 29 & $-6.0$ pp & 0.922 \\
\midrule
\multicolumn{6}{l}{\textit{Perception Weighting \& Completion Stopping}} \\
Isolated Contact Readout & 60.0\% & 61.3 $\pm$ 4.6\% & 5 & $-22.7$ pp & 0.00014 \\
Unweighted Readout (No Eq.~1) & 69.3\% & 74.0 $\pm$ 3.5\% & 23 & $-10.0$ pp & 0.148 \\
2D Visual-Only Completion & \textbf{86.0\%} & \textbf{89.3 $\pm$ 10.3\%} & \textbf{37} & $+5.3$ pp & 0.139 \\
\bottomrule
\end{tabular}%
}
\end{table}

\begin{table}[t]
\centering
\caption{Flat Execution-Rule Mechanism Adaptations on Procedural Bank A (150 Trials Each)}
\label{tab:act_dvac}
{%
\small
\setlength{\tabcolsep}{3pt}
\begin{tabular}{lccccc}
\toprule
\textbf{Controller (Shared 10.2M Backbone)} & \textbf{Primary} & \textbf{Released} & \textbf{Ever} & \textbf{$\Delta$ vs. Consensus} & \textbf{Inf. Time} \\
 & & & & \textbf{($p_{\text{Holm}}$)} & \textbf{(s/trial)} \\
\midrule
Flat CNN Consensus (5.1M) & 15.3\% & 36.7 $\pm$ 5.0\% & 43.3\% & $-4.0$ pp (0.922) & 5.55 \\
Flat Transformer Consensus (10.2M) & 19.3\% & 40.7 $\pm$ 5.0\% & 45.3\% & -- & 12.50 \\
\quad + ACT-Style Temporal Ensembling & 15.3\% & 35.3 $\pm$ 3.1\% & 37.3\% & $-5.3$ pp (0.922) & 12.53 \\
\quad + DVAC-Style Adaptive Chunking & 8.0\% & 28.0 $\pm$ 3.5\% & 33.3\% & $-12.7$ pp (0.030) & \textbf{1.57} \\
\midrule
Fixed-Phase Flow (Neural) & 80.0\% & 84.0 $\pm$ 9.2\% & 91.3\% & $+43.3$ pp (0.00014) & 2.42 \\
Soft Play (Exact $k$-NN, Prop.) & 81.3\% & $84.0 \pm 2.0\%$ & 96.0\% & $+43.3$~pp (--) & -- \\
\bottomrule
\multicolumn{6}{p{0.97\linewidth}}{\footnotesize \textit{Note:} Soft Play is listed as a reference row from the Bank~A replication (Table~\ref{tab:zero_retry}). No paired Holm test was run against the initial-run Flat Transformer consensus, and its evaluation records total rollout time rather than isolated inference latency.}
\end{tabular}%
}
\end{table}

\begin{table}[t]
\centering
\caption{Paired Tracker-Decoupling and 2D Object-Centric Flat Contrasts on Procedural Bank~B (Released, $n = 150$, Fixed-Phase 16-Waypoint Interface)}
\label{tab:motor_and_2d_contrasts}
{%
\small
\setlength{\tabcolsep}{3.5pt}
\begin{tabular}{llccc}
\toprule
\textbf{Family} & \textbf{Candidate $-$ Control} & \textbf{$\Delta$ pp} & \textbf{World-Cluster 95\% CI} & \textbf{Holm $p$} \\
\midrule
Tracker & Keyframes (Prop.) $-$ Keyframes (Neural) & $+6.7$ & $[-4.0, +17.3]$ & 0.279 \\
Tracker & Clock Trees (Prop.) $-$ Clock Trees (Neural) & $+7.3$ & $[+2.0, +13.3]$ & 0.058 \\
Tracker & Measured Flow (Prop.) $-$ Measured Flow (Neural) & $+10.0$ & $[+2.7, +18.0]$ & 0.058 \\
Tracker & Keyframes (Prop.) $-$ Literal AWE (Prop.) & $+61.3$ & $[+49.3, +73.3]$ & 0.00006 \\
Tracker & Clock Trees (Prop.) $-$ Literal AWE (Prop.) & $+68.0$ & $[+58.0, +78.0]$ & 0.00006 \\
Tracker & Measured Flow (Prop.) $-$ Literal AWE (Prop.) & $+68.7$ & $[+58.0, +78.7]$ & 0.00006 \\
\midrule
Flat & 2D-Object Transformer $-$ Measured Flow (Neural) & $-38.7$ & $[-49.3, -28.0]$ & 0.00002 \\
Flat & 2D-Object Transformer $-$ 3D-Teacher Transformer & $+2.7$ & $[-3.3, +8.7]$ & 0.530 \\
\midrule
Schedule & Keyframes (Prop.\ $-$ Neural, 12/3--12) & $+10.0$ & $[+2.0, +19.3]$ & 0.191 \\
Schedule & Clock Trees (Prop.\ $-$ Neural, 12/3--12) & $+6.0$ & $[-1.3, +13.3]$ & 0.368 \\
Schedule & Measured Flow (Prop.\ $-$ Neural, 12/3--12) & $+7.3$ & $[-0.7, +16.0]$ & 0.368 \\
Schedule & Keyframes (Prop., 12/3--12) $-$ AWE (Prop.) & $+64.7$ & $[+54.0, +74.7]$ & 0.00009 \\
Schedule & Clock Trees (Prop., 12/3--12) $-$ AWE (Prop.) & $+66.7$ & $[+56.7, +76.0]$ & 0.00009 \\
Schedule & Measured Flow (Prop., 12/3--12) $-$ AWE (Prop.) & $+66.0$ & $[+55.3, +76.0]$ & 0.00009 \\
Schedule & Keyframes (Neural $-$ Prop., 8/2--4) & $-75.3$ & $[-84.7, -64.7]$ & 0.00009 \\
Schedule & Clock Trees (Neural $-$ Prop., 8/2--4) & $-7.3$ & $[-15.3, 0.0]$ & 0.368 \\
Schedule & Measured Flow (Neural $-$ Prop., 8/2--4) & $-9.3$ & $[-19.3, 0.0]$ & 0.368 \\
\bottomrule
\multicolumn{5}{p{0.96\linewidth}}{\footnotesize \textit{Note:} Waypoint-advancement schedules are written as \texttt{tol/min--max}, specifying the reaching tolerance in millimeters followed by the minimum dwell and maximum command allowance per waypoint. Here \texttt{12/3--12} is the default neural-tracker scheduler and \texttt{8/2--4} is the default AWE proportional scheduler.}
\end{tabular}%
}
\end{table}

\begin{table}[t]
\centering
\caption{Paired Released Contrasts for Contact-Aligned Play Paths on Procedural Bank~B ($n=150$)}
\label{tab:soft_contrasts}
\small
\setlength{\tabcolsep}{4.5pt}
\begin{tabular}{llccc}
\toprule
Family (Tests) & Candidate $-$ Reference & $\Delta$ (pp) & 95\% CI (pp) & Holm $p$ \\
\midrule
Warp/Tracker (14) & Exact Soft $-$ Start Translation & $+76.0$ & $[+66.7, +84.7]$ & 0.00014 \\
Warp/Tracker (14) & Hard Snap $-$ Start Translation & $+78.0$ & $[+68.0, +87.3]$ & 0.00014 \\
Warp/Tracker (14) & Exact Soft $-$ Fixed Flow (Prop.) & $0.0$ & $[-4.0, +4.0]$ & 1.000 \\
Warp/Tracker (14) & Hard Snap $-$ Fixed Flow (Prop.) & $+2.0$ & $[-3.3, +8.0]$ & 1.000 \\
Warp/Tracker (14) & Hard Snap (Neural) $-$ Fixed Flow (Neural) & $-2.0$ & $[-9.3, +5.3]$ & 1.000 \\
Warp/Tracker (14) & Hard Snap (Neural) $-$ Fixed Flow (Prop.) & $-9.3$ & $[-16.7, -2.0]$ & 0.253 \\
\midrule
Cluster/Stop (5) & e-means $-$ Lloyd, ($K=256$, Clamped) & $-0.7$ & $[-7.3, +6.7]$ & 1.000 \\
Cluster/Stop (5) & Clustered Play (Soft) $-$ Exact Soft & $+1.3$ & $[-3.3, +6.0]$ & 1.000 \\
Cluster/Stop (5) & Clustered Play (Soft) $-$ Fixed Flow (Prop.) & $+1.3$ & $[-4.0, +6.7]$ & 1.000 \\
Cluster/Stop (5) & Exact Soft (2D Stop) $-$ Exact Soft & $+3.3$ & $[-0.7, +8.0]$ & 0.940 \\
Cluster/Stop (5) & Hard Snap (2D Stop) $-$ Hard Snap & $+4.0$ & $[+0.7, +8.0]$ & 0.311 \\
\midrule
Readout/Selector (4) & Isolated $-$ Exact Soft & $-16.7$ & $[-24.7, -9.3]$ & 0.00028 \\
Readout/Selector (4) & Pooled MLP $-$ Exact Soft & $0.0$ & $[-6.7, +6.0]$ & 1.000 \\
Readout/Selector (4) & Unweighted $-$ Exact Soft & $-4.7$ & $[-10.7, +1.3]$ & 0.640 \\
Readout/Selector (4) & Passive 0-Int.\ RCD $-$ Exact Soft & $-2.7$ & $[-6.0, 0.0]$ & 0.640 \\
\midrule
Generators (6) & Endpoint Flow (Soft) $-$ Start Translation & $+73.3$ & $[+62.0, +83.3]$ & 0.00006 \\
Generators (6) & ExtraTrees (Soft) $-$ Start Translation & $+75.3$ & $[+64.0, +85.3]$ & 0.00006 \\
Generators (6) & Endpoint Flow (Soft) $-$ Exact Soft & $-2.7$ & $[-9.3, +3.3]$ & 1.000 \\
Generators (6) & ExtraTrees (Soft) $-$ Exact Soft & $-0.7$ & $[-7.3, +5.3]$ & 1.000 \\
\midrule
Start-Only Cube (3) & e-means (Soft) $-$ e-means (Start) & $+84.0$ & $[+76.0, +91.3]$ & 0.00003 \\
Start-Only Cube (3) & Endpoint Flow (Soft) $-$ Flow (Start) & $+12.0$ & $[+5.3, +19.3]$ & 0.0033 \\
Start-Only Cube (3) & ExtraTrees (Soft) $-$ ExtraTrees (Start) & $+77.3$ & $[+67.3, +86.0]$ & 0.00003 \\
\midrule
Raw vs.\ Soft (2) & Endpoint Flow (Soft) $-$ Flow (Raw) & $-4.7$ & $[-12.7, +2.7]$ & 0.636 \\
Raw vs.\ Soft (2) & ExtraTrees (Soft) $-$ ExtraTrees (Raw) & $-2.0$ & $[-8.0, +3.3]$ & 0.655 \\
Raw vs.\ Start (2) & Endpoint Flow (Raw) $-$ Flow (Start) & $+16.7$ & $[+10.0, +24.0]$ & 0.00004 \\
Raw vs.\ Start (2) & ExtraTrees (Raw) $-$ ExtraTrees (Start) & $+79.3$ & $[+70.0, +87.3]$ & 0.00002 \\
\bottomrule
\multicolumn{5}{p{0.96\linewidth}}{\footnotesize \textit{Note:} Results use two-sided paired world-cluster sign-flip permutation tests (100,000 draws) with 20,000-draw percentile bootstrap 95\% CIs. Holm--Bonferroni correction is applied separately within each pre-specified comparison family. Warp/Tracker and Generators list the key contrasts (6 of 14 and 4 of 6) while adjusting across the full families, whereas the remaining families list all contrasts. Start Translation in the first family denotes exact $k$-NN start-only. All proportional-tracker arms (Prop.) use the matched 12/3--12 schedule. Hard Snap (Neural) reached 116/150 (77.3\%) Released.}
\end{tabular}
\end{table}


\begin{figure}[t]
\centering
\includegraphics[width=0.55\linewidth]{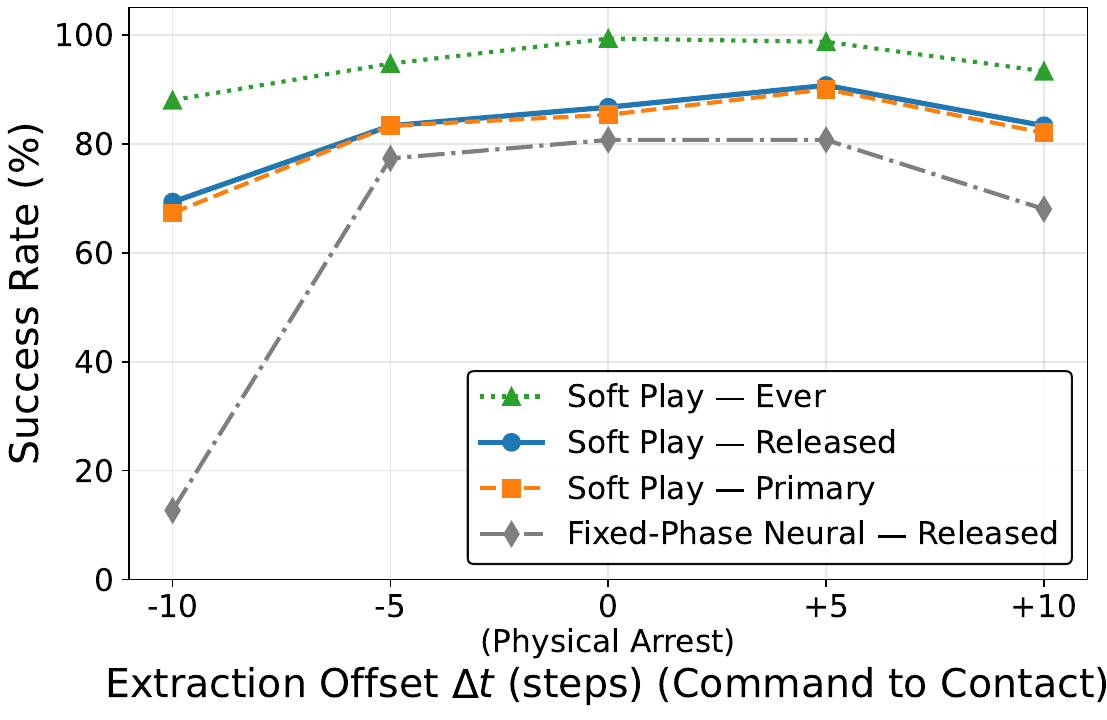}
\caption{\textbf{Temporal supervision alignment sensitivity.} Shifting all 64 sampled XYZ and aperture indices by $\Delta t \in \{-10,-5,0,+5,+10\}$ steps while keeping original witnesses fixed for soft warping yields a broad plateau around contact and a significant drop only at $\Delta t = -10$ (69.3\% vs.\ 86.7\% Released, $p_{\text{Holm}} = 0.0025$). For reference, the fixed-phase 16-waypoint neural tracker (shifting XYZ targets only) collapses to 12.7\% at $\Delta t = -10$.}
\label{fig:4}
\end{figure}

\subsection{Internal Component Attribution and Flat Execution-Rule Controls}
\label{app:internal_and_exec}

Table~\ref{tab:v44_factorial} reports the complete internal attribution suite on locked Procedural Bank~A, holding the worlds, readout weights (except Isolated and Unweighted), consequence selector, and 16-waypoint tracker interface fixed. Within the $3 \times 2$ temporal-XYZ factorial, clamping start, pick, and place endpoints under the fixed gripper-phase schedule absorbs moderate extraction differences: \texttt{Command-Onset Flow} (82.7\%) performs comparably to \texttt{Measured Flow} (84.0\%, $p_{\text{Holm}} = 1.000$), while \texttt{Clock-Window ExtraTrees} (88.0\%) scores numerically above \texttt{Measured-Closure ExtraTrees} (79.3\%, within-tree $\Delta = -8.7$~pp, $p_{\text{Holm}} = 0.278$; vs.\ \texttt{Command-Onset ExtraTrees} $+2.7$~pp, $p_{\text{Holm}} = 1.000$). Direct geometric keyframes (78.0\%) likewise remain competitive with neural flow matching ($p_{\text{Holm}} = 0.922$). On perception and stopping, removing projection-consistency weighting (Equation~\ref{eq:proj_residual}) reduces Released success by a suggestive but non-confirmed $-10.0$~pp ($p_{\text{Holm}} = 0.148$), whereas replacing the learned 3D elevation check with 2D visual-mask completion improves performance to 89.3\% (and retains a $+4.7$~pp advantage on the zero-retry Bank~A repeat, $p_{\text{Holm}} = 0.033$, as well as 80.7\% vs.\ 79.3\% on Bank~B), with both stopping rules exhibiting zero false-hold intervals ($\ge 20$ commands).

Table~\ref{tab:act_dvac} evaluates the ACT-style temporal ensembling and DVAC-style adaptive chunking adaptations (Appendix~\ref{appsec:MechAdapts}) directly on the locked 10.2M Flat Transformer backbone on Bank~A. Scaling backbone capacity from 5.1M CNN to 10.2M Transformer yields only $+4.0$~pp ($p_{\text{Holm}} = 0.922$). Adding ACT-style exponential ensembling shows no significant change ($-5.3$~pp, $p_{\text{Holm}} = 0.922$), while DVAC-style adaptive chunking reduces per-trial inference latency by $8\times$ (12.50~s to 1.57~s) at the cost of a significant $-12.7$~pp drop in Released success ($p_{\text{Holm}} = 0.030$). Neither execution rule resolves multi-object relational tasks, scoring 0/30 on Swap and $\le 1$/45 on Stack.

To separate high-level path generation from low-level tracker capacity, Table~\ref{tab:motor_and_2d_contrasts} reports paired Released contrasts on Procedural Bank~B. Replacing the frozen 5.13M neural tracker (12~mm tolerance and 3 to 12 commands per waypoint) with the fixed-gain proportional tracker from AWE (8~mm tolerance, 2 to 4 commands per waypoint, 0.05~m translation scale, and 0.3~rad yaw scale) raises Released success to 82.0\% for Direct Keyframes, 88.7\% for Clock ExtraTrees, and 89.3\% for Measured Flow (per-family counts in Table~\ref{tab:per_family}). All three exceed literal proportional AWE (20.7\%) by $+61.3$ to $+68.7$~pp ($p_{\text{Holm}} = 0.00006$), with no significant difference from the neural tracker ($p_{\text{Holm}} \ge 0.058$). Holding waypoint-advancement schedules strictly equal across executors removes the scheduler difference. Under the neural 12/3--12 schedule, proportional tracking still reaches 85.3\% (128/150) for Direct Keyframes, 87.3\% (131/150) for Clock ExtraTrees, and 86.7\% (130/150) for Measured Flow (all 85.3\% Primary), remaining $+6.0$ to $+10.0$~pp above the same-schedule neural tracker ($p_{\text{Holm}} \ge 0.191$) and $+64.7$ to $+66.7$~pp above proportional AWE ($p_{\text{Holm}} = 0.00009$). Conversely, forcing the neural tracker onto the tighter 8/2--4 schedule keeps learned paths comparable at 81.3\% for Clock ExtraTrees and 80.0\% for Measured Flow ($p_{\text{Holm}} = 0.368$ vs.\ proportional), while neural keyframes collapse to 6.7\% ($-75.3$~pp, $p_{\text{Holm}} = 0.00009$) as median transaction restarts jump from 2 to 18 under the 4-command waypoint cap. Together, these controls show no gain from low-level neural tracker capacity once the contact interface is grounded.

To separate 2D entity factorization from 3D contact grounding, Table~\ref{tab:motor_and_2d_contrasts} also evaluates a matched 10.2M flat Action Transformer (10.23M Double and 11.09M Single parameters) conditioned on Hungarian-matched 2D object descriptors with all 3D teacher features and distillation losses removed. It reaches 22.0\% Primary and 40.7\% Released on Bank~B, performing comparably to the 3D-teacher flat Transformer ($+2.7$~pp, $p_{\text{Holm}} = 0.530$) and remaining $-38.7$~pp below the neural-tracker hierarchy ($p_{\text{Holm}} = 0.00002$). Its Native first-hit scores ($\sim$100.0\% Single, 58.0\% Double, and 12.0\% zero-shot Triple, with all 18 Triple hits coming from single-object pick-and-place in Table~\ref{tab:per_family}) confirm that 2D object factorization alone does not solve multi-object rearrangement.

Table~\ref{tab:soft_contrasts} reports the paired Bank~B Released contrasts for the contact-aligned play-path interface. Completing the unwarped ablation across all four generators reveals a split by prediction frame. Absolute-coordinate retrieval collapses under start-only translation, dropping exact $k$-NN to 10.7\% (16/150, 66.3~mm median issued pickup miss versus 1.46~mm soft) and e-means to 4.0\% (6/150, 93.5~mm miss). By contrast, executing the two first-contact-relative regressors raw without start translation or warping keeps Endpoint Flow at 88.7\% (133/150, 3.37~mm issued pickup miss, 6.08~mm place miss, 35/45 Stack) and ExtraTrees at 88.0\% (132/150, 2.00~mm pickup miss, 5.38~mm place miss). Although raw ExtraTrees starts with a 106.6~mm median gap at decision zero, the proportional tracker reaches the first simplified waypoint within 12~mm by command 12 in all 150 initial approaches (median 5 commands). Neither raw-versus-soft Cube contrast is significant ($p_{\text{Holm}} \ge 0.636$), though intervals spanning zero do not establish equivalence. Applying rigid start-only translation hurts both regressors, lowering Flow to 72.0\% (108/150, 8.14~mm issued pickup miss, 15/45 Stack) and ExtraTrees to 8.7\% (13/150, 109.6~mm issued pickup miss), because shifting every sample to fix the 106.6~mm start error displaces its 1.35~mm pre-clipping raw pickup to 110.2~mm. Once softly anchored, all four generators perform comparably to one another and to fixed-phase Flow under the same proportional schedule. Under hard snapping, the 256-prototype e-means clusters perform comparably to closed-loop Lloyd $k$-means++ (87.3\% versus 88.0\%) with zero dead clusters. Transferring hard-snapped paths to the frozen neural tracker reaches 77.3\% Released without a keyframe-style collapse, though Swap drops from 30/30 proportional to 16/30 neural.

Three brief diagnostics clarify the remaining Bank~B numbers. First, on Stack, 36 of 45 trials under both Exact Soft and Hard Snap sustain ten consecutive valid frames with 3D stopping, yet 9 and 11 later restart and lose the stack. Switching to 2D mask-only stopping reduces those losses to 3 and 4, recovering 6 prior Primary failures per arm with zero prolonged ($\ge 20$-command) false holds. Second, none of the 60 audited Swap trials logged an explicit detour, so their wins reflect repeated direct attempts, lateral displacement, and temporary stacking rather than deliberate buffer planning, though geometric traces alone cannot separate finger pushing from cube impact. Relying on incidental displacement assumes objects tolerate bumping and may not transfer to fragile items or tightly constrained workspaces. Third, in the Figure~\ref{fig:4} temporal-offset sweep, 6,532 and 6,494 of the 15,003 shifted source windows lose their two-switch gripper profile at $\Delta t = -10$ and $+10$ from boundary clipping, yet zero of the 150 retrieved first motions do. The asymmetric drop at $\Delta t = -10$ therefore cannot be attributed simply to omitting the first release.

\begin{table}[t]
\centering
\caption{Data-Exposure Fairness and Representation Controls on Fresh Procedural Bank B (150 Trials Each)}
\label{tab:fairness}
{%
\footnotesize
\setlength{\tabcolsep}{3pt}
\begin{tabular}{lccccc}
\toprule
\textbf{Method / Control} & \textbf{Ever} & \textbf{Primary} & \textbf{Released} & \textbf{Hierarchy Gain} & \textbf{Holm $p$} \\
\midrule
Matched Flat CNN (Standard Play) & 45.3\% & 20.0\% & 40.7\% (61/150) & $+38.7$ pp & -- \\
Flat Transformer (2D Obj., No 3D Teacher) & 43.3\% & 22.0\% & 40.7\% (61/150) & $+38.7$ pp & 0.00002 \\
Matched Flat Transformer (3D Teacher) & 44.0\% & 21.3\% & 38.0\% (57/150) & $+41.3$ pp & -- \\
Literal Neural AWE (Standard Play) & 44.0\% & 30.7\% & 40.0\% (60/150) & $+39.3$ pp & 0.00008 \\
Repaired Transformer AWE (Neural) & 42.7\% & 24.7\% & 41.3\% (62/150) & $+38.0$ pp & 0.00008 \\
\midrule
Intervention-Replay Flat ($+$192 Traces) & 43.3\% & 18.7\% & 40.0\% (60/150) & $+39.3$ pp & -- \\
Intervention-Replay Neural AWE ($+$192 Traces) & 45.3\% & 32.0\% & 40.0\% (60/150) & $+39.3$ pp & 0.00008 \\
Source-Union Flat (S+D+T $+$ 192 Traces) & 41.3\% & 36.7\% & 38.7\% (58/150) & $+40.7$ pp & -- \\
Source-Union Neural AWE (S+D+T $+$ 192 Traces) & 34.7\% & 32.0\% & 33.3\% (50/150) & $+46.0$ pp & 0.00008 \\
\midrule
Fixed-Phase Flow (Neural) & 91.3\% & 78.0\% & 79.3\% (119/150) & -- & -- \\
Soft Play (Exact $k$-NN, Prop.) & 99.3\% & 85.3\% & 86.7\% (130/150) & -- & -- \\
Clustered Play (e-means, Prop.) & 97.3\% & 87.3\% & 88.0\% (132/150) & -- & -- \\
\bottomrule
\multicolumn{6}{p{0.97\linewidth}}{\footnotesize \textit{Note:} Hierarchy Gain and Holm $p$-values reference Fixed-Phase Flow (Neural). Soft Play and Clustered Play are shown as matched-schedule reference rows, extending those Bank~B margins by an additional +7.3 and +8.7~pp.}
\end{tabular}%
}
\end{table}

\begin{table}[t]
\centering
\caption{Per-Task-Family Breakdown Across Procedural Bank B and Native OGBench (150 Trials/Bank). \texttt{Pri./Rel.} denotes Primary and Released counts. Task abbreviations denote Single (\texttt{Sng.}), Pick-and-Place (\texttt{PnP}), Placement (\texttt{Plc.}), Swap (\texttt{Swp.}), Unstack (\texttt{Uns.}), Cycle (\texttt{Cyc.}), and Stack (\texttt{Stk.}).}
\label{tab:per_family}
\resizebox{\textwidth}{!}{%
\footnotesize
\setlength{\tabcolsep}{3pt}
\begin{tabular}{lcccc|cccc|ccccc}
\toprule
& \multicolumn{4}{c|}{\textbf{Procedural Bank B (Pri. / Rel.)}} & \multicolumn{4}{c|}{\textbf{Native Double (First-Hit)}} & \multicolumn{5}{c}{\textbf{Native Triple (First-Hit)}} \\
\cmidrule(lr){2-5} \cmidrule(lr){6-9} \cmidrule(lr){10-14}
\textbf{Method} & Sng. (/30) & Plc. (/45) & Swp. (/30) & Stk. (/45) & PnP & Plc. & Swp. & Stk. & PnP & Plc. & Uns. & Cyc. & Stk. \\
& (Pri./Rel.) & (Pri./Rel.) & (Pri./Rel.) & (Pri./Rel.) & (/30) & (/60) & (/30) & (/30) & (/30) & (/30) & (/30) & (/30) & (/30) \\
\midrule
Flat CNN & 3 / 29 & 26 / 30 & 1 / 1 & 0 / 1 & 30 & 55 & 1 & 5 & 30 & 13 & 4 & 0 & 0 \\
2D-Obj. Transf. & 3 / 27 & 29 / 31 & 0 / 2 & 1 / 1 & 30 & 55 & 2 & 0 & 18 & 0 & 0 & 0 & 0 \\
Neural AWE & 16 / 29 & 28 / 29 & 1 / 1 & 1 / 1 & 30 & 47 & 0 & 3 & 30 & 1 & 0 & 0 & 0 \\
\midrule
Isolated Hier. & 30 / 30 & 43 / 45 & 17 / 20 & 4 / 5 & -- & -- & -- & -- & -- & -- & -- & -- & -- \\
Pooled Hier. & 30 / 30 & 45 / 45 & 18 / 21 & 22 / 22 & -- & -- & -- & -- & -- & -- & -- & -- & -- \\
Measured Flow & 30 / 30 & 45 / 45 & 17 / 19 & 25 / 25 & 30 & 60 & 22 & 26 & 29 & 27 & 22 & 27 & 6 \\
Visual-Only & 30 / 30 & 45 / 45 & 17 / 19 & 27 / 27 & 30 & 60 & 20 & 26 & 29 & 27 & 22 & 26 & 8 \\
Clock Trees & 30 / 30 & 45 / 45 & 19 / 21 & 27 / 26$^\dagger$ & 30 & 60 & 22 & 25 & 29 & 27 & 17 & 26 & 2 \\
\midrule
Keyframes (Neural) & 30 / 30 & 45 / 45 & 9 / 11 & 27 / 27 & 30 & 60 & 10 & 24 & 29 & 27 & 21 & 23 & 4 \\
Keyframes (Prop.) & 30 / 30 & 45 / 45 & 27 / 27 & 21 / 21 & -- & -- & -- & -- & -- & -- & -- & -- & -- \\
Clock Trees (Prop.) & 30 / 30 & 45 / 45 & 27 / 27 & 31 / 31 & -- & -- & -- & -- & -- & -- & -- & -- & -- \\
Measured Flow (Prop.) & 30 / 30 & 43 / 43 & 28 / 28 & 32 / 33 & -- & -- & -- & -- & -- & -- & -- & -- & -- \\
\midrule
Exact $k$-NN (Start) & 9 / 9 & 2 / 2 & 3 / 3 & 2 / 2 & -- & -- & -- & -- & -- & -- & -- & -- & -- \\
e-means (Start) & 6 / 6 & 0 / 0 & 0 / 0 & 0 / 0 & -- & -- & -- & -- & -- & -- & -- & -- & -- \\
Endpoint Flow (Raw) & 30 / 30 & 43 / 43 & 24 / 25 & 34 / 35 & -- & -- & -- & -- & -- & -- & -- & -- & -- \\
Endpoint Flow (Start) & 30 / 30 & 41 / 41 & 22 / 22 & 16 / 15 & -- & -- & -- & -- & -- & -- & -- & -- & -- \\
ExtraTrees (Raw) & 30 / 30 & 45 / 45 & 28 / 28 & 29 / 29 & -- & -- & -- & -- & -- & -- & -- & -- & -- \\
ExtraTrees (Start) & 12 / 12 & 0 / 0 & 1 / 1 & 0 / 0 & -- & -- & -- & -- & -- & -- & -- & -- & -- \\
Exact $k$-NN (Soft) & 30 / 30 & 45 / 45 & 27 / 29 & 26 / 26 & 30 & 60 & 23 & 29 & 29 & 27 & 23 & 30 & 6 \\
Clustered Play (Soft) & 30 / 30 & 45 / 45 & 27 / 27 & 29 / 30 & 30 & 60 & 24 & 27 & 29 & 27 & 21 & 30 & 3 \\
Hard Snap (Exact) & 30 / 30 & 45 / 45 & 30 / 30 & 27 / 28 & 30 & 60 & 27 & 28 & 29 & 27 & 24 & 29 & 4 \\
Endpoint Flow (Soft) & 30 / 30 & 43 / 43 & 23 / 26 & 28 / 27 & -- & -- & -- & -- & -- & -- & -- & -- & -- \\
ExtraTrees (Soft) & 30 / 30 & 43 / 43 & 25 / 26 & 30 / 30 & -- & -- & -- & -- & -- & -- & -- & -- & -- \\
Hard Snap (Neural) & 30 / 30 & 44 / 45 & 13 / 16 & 25 / 25 & -- & -- & -- & -- & -- & -- & -- & -- & -- \\
Exact Soft (2D Stop) & 30 / 30 & 45 / 45 & 28 / 30 & 30 / 30 & -- & -- & -- & -- & -- & -- & -- & -- & -- \\
Hard Snap (2D Stop) & 30 / 30 & 45 / 45 & 30 / 30 & 33 / 34 & -- & -- & -- & -- & -- & -- & -- & -- & -- \\
Isolated (Soft) & 30 / 30 & 45 / 45 & 22 / 25 & 5 / 5 & -- & -- & -- & -- & -- & -- & -- & -- & -- \\
Pooled MLP (Soft) & 30 / 30 & 44 / 44 & 28 / 30 & 25 / 26 & -- & -- & -- & -- & -- & -- & -- & -- & -- \\
Unweighted (Soft) & 22 / 27 & 44 / 44 & 26 / 26 & 25 / 26 & -- & -- & -- & -- & -- & -- & -- & -- & -- \\
RCD 0-Int.\ (Soft) & 30 / 30 & 45 / 45 & 22 / 25 & 26 / 26 & -- & -- & -- & -- & -- & -- & -- & -- & -- \\
\bottomrule
\multicolumn{14}{p{0.99\linewidth}}{\footnotesize \textit{Note:} $^\dagger$One autonomous Clock Trees stack (27 Primary) toppled during the 50-command withdrawal probe (26 Released).}
\end{tabular}%
}
\end{table}




\begin{table}[t]
\centering
\caption{Full-Budget Native Stability Extensions Without Early Termination (150 Trials Each)}
\label{tab:native_stability}
{%
\footnotesize
\setlength{\tabcolsep}{3pt}
\begin{tabular}{lcccc|cccc}
\toprule
& \multicolumn{4}{c|}{\textbf{Native Double Extension (500+50)}} & \multicolumn{4}{c}{\textbf{Native Triple Extension (1000+50)}} \\
\cmidrule(lr){2-5} \cmidrule(lr){6-9}
\textbf{Method} & Ever & Pri. & Rel. (Mean $\pm$ SD) & Stk. (E/P/R) & Ever & Pri. & Rel. (Mean $\pm$ SD) & Stk. (E/P/R) \\
\midrule
Matched Flat CNN & 91 & 80 & 56.0 $\pm$ 2.0\% (84) & 5 / 1 / 1 & 46 & 45 & 30.0 $\pm$ 5.3\% (45) & 0 / 0 / 0 \\
Literal Neural AWE & 86 & 80 & 52.7 $\pm$ 3.1\% (79) & 3 / 1 / 1 & 33 & 27 & 18.7 $\pm$ 1.2\% (28) & 0 / 0 / 0 \\
Source-Union Flat & 72 & 68 & 47.3 $\pm$ 5.8\% (71) & -- & 60 & 57 & 38.7 $\pm$ 2.3\% (58) & -- \\
Source-Union AWE & 56 & 51 & 34.7 $\pm$ 9.9\% (52) & -- & 40 & 38 & 25.3 $\pm$ 4.2\% (38) & -- \\
\midrule
Fixed-Phase Flow (N.) & 136 & 120 & 84.0 $\pm$ 5.3\% (126) & 26 / 13 / 15 & 114 & 106 & 71.3 $\pm$ 1.2\% (107) & 7 / 0 / 0 \\
Visual-Only Flow & 135 & 122 & 84.7 $\pm$ 3.1\% (127) & 26 / 14 / 16 & 114 & 107 & 72.0 $\pm$ 2.0\% (108) & 7 / 1 / 2 \\
Clock Trees & 133 & 124 & 84.0 $\pm$ 3.5\% (126) & 25 / 18 / 19 & 96 & 94 & 63.3 $\pm$ 4.2\% (95) & 1 / 0 / 0 \\
Keyframes (Neural) & 123 & 118 & $80.0 \pm 5.3\%$ (120) & 24 / 19 / 20 & 104 & 97 & $66.7 \pm 1.2\%$ (100) & 5 / 0 / 0 \\
\midrule
Soft Play (Exact $k$-NN) & 142 & 136 & $91.3 \pm 7.0\%$ (137) & 29 / 23 / 24 & 115 & 109 & $72.7 \pm 1.2\%$ (109) & 6 / 0 / 0 \\
Clustered Play (e-means) & 141 & 133 & $88.0 \pm 10.6\%$ (132) & 27 / 19 / 18 & 110 & 104 & $69.3 \pm 2.3\%$ (104) & 3 / 0 / 0 \\
Hard Snap (Exact $k$-NN) & 145 & 135 & $91.3 \pm 3.1\%$ (137) & 28 / 19 / 21 & 113 & 110 & $73.3 \pm 2.3\%$ (110) & 4 / 1 / 1 \\
\bottomrule
\end{tabular}%
}
\end{table}

\subsection{Data-Exposure Fairness, Per-Task-Family Breakdowns, and Native Stability}
\label{app:fairness_and_families}

To verify that neither the 192 active intervention traces nor combined multi-corpus exposure accounts for the hierarchy's advantage, Table~\ref{tab:fairness} compares \texttt{Intervention-Replay} and \texttt{Source-Union} continuations of the flat and AWE baselines on the Procedural Bank~B. Across all data-exposure controls, the Fixed-Phase Flow (Neural) retains a $+38.0$ to $+46.0$~pp Released gain ($p_{\text{Holm}} = 0.00008$ across all prespecified neural AWE contrasts; proportional-tracker AWE scored lower across all conditions at 13--31/150 Released). The same gap persists on Native Double / Triple (First-Hit), where \texttt{Source-Union} Flat reaches 50.7\% / 39.3\% and \texttt{Source-Union} Neural AWE reaches 36.7\% / 26.7\%, well below Fixed-Phase Flow (92.0\% / 74.0\%) and Soft Play (94.7\% / 76.7\%).

Disaggregating results by task family (Table~\ref{tab:per_family}; Double Placement combines native tasks 2 and 3) pinpoints where flat policies and waypoint baselines fail. Both Matched Flat CNN and Neural AWE reliably reach Single-cube targets (29/30 Released on Bank~B; 30/30 Native PnP), yet collapse almost completely on relational rearrangement—scoring 1/30 on Procedural Swap, 1/45 on Procedural Stack, and 0/30 on Native Triple Cycle and Stack. Furthermore, auditing all 30 Procedural Single rollouts reveals why Flat CNN drops from 29/30 Released to 3/30 Primary: in 26 of 30 trials, the policy hovers over the goal with closed fingers at a median elevation error of 165.7~mm until the evaluator withdrawal probe forces the cube to drop onto the target. By contrast, \texttt{Source-Union} Flat and AWE both achieve 30/30 Primary without probe rescues, confirming that autonomous release is learnable by flat policies.

Table~\ref{tab:native_stability} reports separate full-budget paired rollouts on Native Double (500$+$50 steps) and Native Triple (1000$+$50 steps) with early termination disabled, isolating post-arrival stability on unmodified benchmark goals. Fixed-Phase Flow (Neural) maintains a $+31.3$~pp Released edge over Neural AWE on Double (84.0\% vs.\ 52.7\%, $p_{\text{Holm}} = 0.00008$) and $+52.7$~pp on Triple (71.3\% vs.\ 18.7\%, $p_{\text{Holm}} = 0.00008$). On these same extensions, Soft Play and Hard Snap reach 91.3\% Released on Double (retaining 24/30 and 21/30 Double Stacks versus 15/30 for Fixed-Phase Flow, $+7.3$~pp, $p_{\text{Holm}} = 0.375$) and 72.7\% and 73.3\% on Triple, while Clustered Play reaches 88.0\% and 69.3\%. Across the full 24-contrast Native Cube family comparing these three play-path arms against neural Fixed-Phase Flow and neural Keyframes, only the three Native Double first-hit gains over neural Keyframes survive correction ($+11.3$ to $+14.0$~pp, $p_{\text{Holm}} \le 0.028$), a comparison that also changes the tracker. Crucially, however, these extensions expose the hierarchy's stacking ceiling: on Native Double Stack, Measured Flow drops from 26/30 Ever to 13/30 Primary and 15/30 Released, and on Native Triple Stack it retains 0/30 Primary and 0/30 Released out of 7/30 Ever (matching 0/30 of 6/30 for Soft Play and 1/30 of 4/30 for Hard Snap, with 2/30 Released for Visual-Only). In the Triple extension, five pre-command startup failures in Clock Trees and one each in \texttt{Source-Union} Flat and AWE are conservatively scored as zero in the 150-trial operational denominators (Clock Trees reaches 95/145 = 65.5\% completed-only vs.\ 63.3\% operational).

\begin{table}[t]
\centering
\caption{Frozen Sensor Robustness Audit on Procedural Bank B (Paired Rerun, 150 Trials Each)}
\label{tab:robustness}
{%
\small
\setlength{\tabcolsep}{4pt}
\begin{tabular}{llcccc}
\toprule
\textbf{Perturbation} & \textbf{Frozen Controller} & \textbf{Primary} & \textbf{Released} & \textbf{Max Err.} & \textbf{Holm $p$} \\
 & & & \textbf{(Mean $\pm$ SD)} & \textbf{(mm)} & \textbf{vs. Clean} \\
\midrule
\multirow{4}{*}{Clean} & Flat CNN Consensus & 22.0\% & 39.3 $\pm$ 5.0\% (59) & 152.8 & -- \\
 & Flat Transformer (10.2M) & 20.7\% & 36.7 $\pm$ 4.2\% (55) & 164.7 & -- \\
 & Fixed-Phase Flow (Neural) & 78.7\% & 80.7 $\pm$ 3.1\% (121) & 33.0 & -- \\
 & Soft Play (Prop.) & \textbf{85.3\%} & \textbf{86.7 $\pm$ 1.2\%} (130) & \textbf{23.9} & -- \\
\midrule
\multirow{4}{*}{Camera ($\pm 5$ cm)} & Flat CNN Consensus & \textbf{25.3\%} & 40.0 $\pm$ 3.5\% (60) & \textbf{127.0} & 1.000 \\
 & Flat Transformer (10.2M) & \textbf{25.3\%} & \textbf{40.7 $\pm$ 3.1\%} (61) & 129.9 & 0.699 \\
 & Fixed-Phase Flow (Neural) & 8.0\% & 10.0 $\pm$ 3.5\% (15) & 204.4 & 0.00017 \\
 & Soft Play (Prop.) & 13.3\% & 14.7 $\pm$ 3.1\% (22) & 210.2 & 0.00015 \\
\midrule
\multirow{4}{*}{Photometric} & Flat CNN Consensus & 4.0\% & 7.3 $\pm$ 1.2\% (11) & 233.5 & 0.00017 \\
 & Flat Transformer (10.2M) & 4.0\% & 8.0 $\pm$ 0.0\% (12) & 229.9 & 0.00017 \\
 & Fixed-Phase Flow (Neural) & 28.7\% & 31.3 $\pm$ 3.1\% (47) & 151.8 & 0.00017 \\
 & Soft Play (Prop.) & \textbf{70.7\%} & \textbf{71.3 $\pm$ 5.8\%} (107) & \textbf{62.7} & 0.0467 \\
\midrule
\multirow{4}{*}{RGB Noise ($\sigma{=}10$)} & Flat CNN Consensus & 0.0\% & 0.0 $\pm$ 0.0\% (0) & 232.9 & 0.00017 \\
 & Flat Transformer (10.2M) & 0.0\% & 0.0 $\pm$ 0.0\% (0) & 234.0 & 0.00017 \\
 & Fixed-Phase Flow (Neural) & 9.3\% & 13.3 $\pm$ 3.1\% (20) & 209.7 & 0.00017 \\
 & Soft Play (Prop.) & \textbf{68.7\%} & \textbf{74.0 $\pm$ 2.0\%} (111) & \textbf{38.8} & 0.0062 \\
\bottomrule
\multicolumn{6}{p{0.97\linewidth}}{\footnotesize \textit{Note:} Photometric shift applies per-channel gains and contrast in [0.8, 1.2] plus brightness offset in [-12, 12].}
\end{tabular}%
}
\end{table}

\subsection{Frozen Sensor Robustness Audit}
\label{app:robustness}

To evaluate sensitivity to unmodeled camera and appearance shifts without retraining, Table~\ref{tab:robustness} stress-tests frozen Bank~B checkpoints under three runtime perturbations applied to both goal and observation streams. These perturbations are a per-world uniform $\pm 5$~cm XYZ camera translation, world-wise photometric jitter (per-channel gains and contrast in $[0.8, 1.2]$ and brightness offset $\pm 12$), and independent per-pixel Gaussian RGB noise ($\sigma = 10$). To ensure strictly paired contrasts, the \textit{Clean} rows report a contemporaneous rerun of the identical frozen checkpoints from exact matching initial simulator states. Minor GPU and renderer non-determinism ($\le 1$--$2$ RGB intensity levels in diverged rollouts) accounts for the small 2/150 differences relative to Table~\ref{tab:baselines} (80.7\% vs.\ 79.3\% Released for Fixed-Phase Flow with the neural tracker, 39.3\% vs.\ 40.7\% for Flat CNN, and 36.7\% vs.\ 38.0\% for Flat Transformer). Under clean inputs, Soft Play with the matched proportional tracker reaches 86.7\% (130/150) Released, staying $+6.0$~pp above the neural-tracker hierarchy ($p_{\text{Holm}} = 0.240$).


Comparing the two hierarchies under appearance shifts localizes the neural-tracker sensitivity to post-selection execution rather than failures of the 3D contact readout. Under photometric jitter, Soft Play with the proportional tracker retains 71.3\% (107/150) Released compared with 31.3\% (47/150) for the neural-tracker hierarchy ($+40.0$~pp, $p_{\text{Holm}} < 0.001$) and 7.3\%--8.0\% for the flat baselines. Under Gaussian RGB noise ($\sigma = 10$), Soft Play retains 74.0\% (111/150) Released compared with 13.3\% (20/150) for the neural-tracker hierarchy ($+60.7$~pp, $p_{\text{Holm}} < 0.001$) and 0.0\% for both flat baselines. A paired first-decision audit across all 150 trials confirms the mechanism. At command 0, the two hierarchies logged bitwise-identical pick and destination coordinates on 150/150 trials under clean, camera-shifted, and noisy inputs, and on 148/150 trials under photometric jitter (with both arms producing no candidate pair on the remaining 2 trials). Median command-0 pick error shifted only slightly from 4.69~mm clean to 5.31~mm under photometric jitter and 5.01~mm under RGB noise. However, early lifts (raising any cube at least 40~mm within the first 100 commands) diverged sharply. Clean trials lifted on 148/150 neural versus 150/150 proportional runs, whereas photometric jitter reduced lifts to 69 versus 141 and RGB noise reduced them to 24 versus 148. Because the two systems differ in both trajectory generation and the tracker's direct exposure to noisy RGB, this is a system-level comparison, though bitwise-identical initial targets localize the divergence to post-selection execution.

By contrast, the $\pm 5$~cm camera translation corrupts the static-camera 3D readout directly, increasing median command-0 pick error to 44.60~mm and dropping early lifts to 19 (neural) and 27 (proportional) out of 150. Both hierarchies therefore fall sharply to 10.0\% (15/150) and 14.7\% (22/150) Released ($+4.7$~pp, $p_{\text{Holm}} = 0.179$), while closed-loop flat policies remain unaffected at 40.0\% and 40.7\% by servoing on relative arm-and-object pixels. Together, these audits separate appearance resilience from geometric calibration. Decoupling low-level tracking from raw pixels eliminates most sensitivity to photometric jitter and RGB noise, leaving unmodeled viewpoint shifts in the static-camera readout as the primary perception bottleneck.

\begin{table}[t]
\centering
\caption{Articulated Scene (\texttt{visual-scene-play-v0}) Motion-Interface Study ($n=150$ per Arm). Columns list total Released success and task splits across \texttt{open}, \texttt{unlock\_and\_lock} (Unlock), and \texttt{rearrange\_medium} (Rearr.), followed by scheduled strokes ending within 40~mm of target for the drawer (Drw), window (Win), and cube, and button-toggle counts (Btn., 0, 1, 2, or 3+ toggles across 250 scheduled presses) under the matched 12/3--12 proportional tracker (Prop.).}
\label{tab:scene_motion}
\small
\setlength{\tabcolsep}{3pt}
\begin{tabular}{lcccccccc}
\toprule
Generator (12/3--12 Prop.) & Total & Open & Unlock & Rearr.\ & Drw & Win & Cube & Btn.\ \\
 & (/150) & (/50) & (/50) & (/50) & (/150) & (/150) & (/50) & (0/1/2/3+) \\
\midrule
Fixed 6-Phase Keyframes & 0 (0.0\%) & 0 & 0 & 0 & 0 & 0 & 50 & 250 / 0 / 0 / 0 \\
Exact $k$-NN (Start Only) & 5 (3.3\%) & 5 & 0 & 0 & 30 & 35 & 0 & 178 / 72 / 0 / 0 \\
e-means (Start Only) & 2 (1.3\%) & 2 & 0 & 0 & 17 & 29 & 0 & 194 / 56 / 0 / 0 \\
Endpoint Flow (Raw) & 121 (80.7\%) & 30 & 47 & 44 & 124 & 149 & 49 & 4 / 246 / 0 / 0 \\
Endpoint Flow (Start Only) & 89 (59.3\%) & 28 & 47 & 14 & 118 & 142 & 24 & 10 / 240 / 0 / 0 \\
ExtraTrees (Raw) & 44 (29.3\%) & 4 & 27 & 13 & 86 & 109 & 50 & 27 / 223 / 0 / 0 \\
ExtraTrees (Start Only) & 5 (3.3\%) & 5 & 0 & 0 & 26 & 18 & 0 & 192 / 58 / 0 / 0 \\
Exact $k$-NN + Hard Snap & 35 (23.3\%) & 31 & 0 & 4 & 74 & 63 & 42 & 9 / 20 / 217 / 4 \\
Exact $k$-NN (Soft Warp) & 99 (66.0\%) & 31 & 40 & 28 & 108 & 145 & 48 & 8 / 242 / 0 / 0 \\
Clustered Play (e-means, Soft) & 113 (75.3\%) & 29 & 44 & 40 & 121 & 150 & 44 & 0 / 250 / 0 / 0 \\
Endpoint Flow (Soft) & 123 (82.0\%) & 31 & 50 & 42 & 128 & 149 & 46 & 0 / 249 / 1 / 0 \\
ExtraTrees (128, Soft) & 126 (84.0\%) & 31 & 50 & 45 & 130 & 150 & 47 & 0 / 250 / 0 / 0 \\
\bottomrule
\multicolumn{9}{p{0.97\linewidth}}{\footnotesize \textit{Note:} Ever, Primary, and Released counts coincide for every arm (750+50 steps) given supplied oracle reset anchors (plus a 25~mm press offset), tool yaw, and operation order. The 250 scheduled button strokes comprise 100 Button~0 and 150 Button~1 presses. Paired Holm-corrected contrasts are reported in the text.}
\end{tabular}
\end{table}

\begin{table}[t]
\centering
\caption{Offline Self-Supervised Monocular 3D Localization on \texttt{visual-scene-play-v0}. Evaluated across 100 validation episodes (100,100 pooled RGB-only frames). Static Med.\ denotes the median error of predicting each slot's constant training median witness on every frame.}
\label{tab:scene_vision}
\small
\setlength{\tabcolsep}{5.5pt}
\begin{tabular}{lcccccc}
\toprule
Target / Stratum & Frames & Median (mm) & Mean (mm) & $<25$~mm & $<40$~mm & Static Med.\ (mm) \\
\midrule
Tabletop cube & 66,839 & 11.9 & 23.1 & 65.5\% & 76.4\% & 83.9 \\
Drawer (all) & 100,100 & 16.5 & 19.2 & 73.1\% & 93.9\% & 68.8 \\
Window (all) & 100,100 & 11.6 & 33.7 & 73.3\% & 78.2\% & 64.9 \\
\quad unlocked & 57,667 & 8.9 & 10.7 & 95.6\% & 99.6\% & 64.9 \\
\quad locked & 42,433 & 41.9 & 65.0 & 43.0\% & 49.1\% & 64.9 \\
Button 0 (fixed site) & 100,100 & 9.5 & 9.5 & 100.0\% & 100.0\% & 10.5 \\
Button 1 (fixed site) & 100,100 & 6.1 & 6.0 & 100.0\% & 100.0\% & 7.0 \\
\bottomrule
\multicolumn{7}{p{0.97\linewidth}}{\footnotesize \textit{Note:} Unlike the window, drawer median error changes little by lock state (17.7~mm locked versus 14.7~mm unlocked).}
\end{tabular}
\end{table}


\section{Articulated Scene Transfer and Monocular Grounding}\label{app:scene} 


\textbf{Motion-Interface Transfer (Table~\ref{tab:scene_motion}).}
To test whether contact-aligned play trajectories transfer beyond rigid pick-and-place, we evaluate the 12 trajectory-generator and alignment arms on 150 locked \texttt{visual-scene-play-v0} episodes using the 15,061-window self-supervised Scene library and the matched 12/3--12 proportional tracker. All generators receive identical oracle reset anchors (including a 25~mm downward press offset), tool yaw, and operation order with no task labels, mechanism-state feedback, or shared cross-domain weights, isolating trajectory execution from visual planning. Across the five-test seed-clustered Holm family on Released success, Exact $k$-NN (Soft Warp) outperforms Fixed 6-Phase Keyframes by $+66.0$~pp ($[+58.0, +74.0]$), Start Translation Only by $+62.7$~pp ($[+54.7, +70.7]$), and Hard Snap by $+42.7$~pp ($[+36.0, +49.3]$, all $p_{\text{Holm}} = 0.00005$). Per-mechanism counts show why rigid schedules and hard clamping fail. Fixed keyframes solve every cube move but miss every handle and button, while hard snapping pulls both the open and close transitions onto point-press targets even though buttons are pressed with already-closed fingers, causing 217/250 double toggles and 0/50 success on \texttt{unlock\_and\_lock}. By contrast, soft warping preserves off-contact closures and achieves 242 to 250 single toggles out of 250. Unlike on homogeneous cubes, generator choice separates performance on articulated motions. Exact $k$-NN trails Clustered Play by $-9.3$~pp ($[-17.3, -1.3]$, $p_{\text{Holm}} = 0.0375$) and Endpoint Flow by $-16.0$~pp ($[-22.7, -9.3]$, $p_{\text{Holm}} = 0.00005$), while ExtraTrees (triggered as a pre-specified sensitivity check after direct velocity-field Flow failed source diagnostics, Appendix~\ref{appsubsec:traj_extr_rules}) performs comparably to Endpoint Flow. Across all four soft generators, most remaining failures occur on drawer slides that briefly reach their targets (133 to 137/150 hits) without retaining them at stroke end (108 to 130/150).

Completing the start-only and raw-decoded ablations on Scene confirms the same split by prediction frame (Table~\ref{tab:scene_motion}). In a separate three-test seed-clustered Holm family pairing each remaining generator against its start-only variant, soft warping outperforms e-means by $+74.0$~pp ($[+66.7, +81.3]$), Endpoint Flow by $+22.7$~pp ($[+15.3, +29.3]$), and ExtraTrees by $+80.7$~pp ($[+75.3, +86.0]$), all with $p_{\text{Holm}} = 0.00003$. Executing the two contact-relative regressors raw without start translation or warping beats start-only translation for both, raising Flow by $+21.3$~pp ($[+14.7, +28.0]$) and ExtraTrees by $+26.0$~pp ($[+20.0, +32.7]$, both $p_{\text{Holm}} = 0.00002$ in a separate two-test family). Compared directly against soft warping (separate two-test family), raw Endpoint Flow reaches 121/150 (80.7\%, $+1.3$~pp for soft, $[-4.0, +6.7]$, $p_{\text{Holm}} = 0.814$, median nearest-waypoint miss 5.0~mm engagement and 8.8~mm end), whereas raw ExtraTrees drops to 44/150 (29.3\%, $+54.7$~pp for soft, $[+47.3, +62.0]$, $p_{\text{Holm}} = 0.00002$). Descriptively, raw Flow therefore sits well above raw ExtraTrees under single-contact anchoring (no direct paired test between the two raw regressors was pre-specified), and dual-contact soft warping closes that gap. Raw ExtraTrees completes all 50/50 cube strokes and 223/250 single button toggles (versus 250/250 soft), yet slips on articulated ends (86/150 drawers, reaching tolerance in 130 before finishing outside in 44, and 109/150 windows) because its first-contact-relative frame anchors engagement (2.6~mm median nearest-waypoint miss) while leaving 19.8~mm median drift at the second contact (versus 0.8 and 1.5~mm soft).

\textbf{Monocular Grounding and Closed-Loop Execution (Table~\ref{tab:scene_vision}).}
Table~\ref{tab:scene_vision} evaluates our 638,735-parameter self-supervised RGB endpoint regressor on 100 held-out Scene validation episodes. Both moving handles localize well below the 25~mm gate and improve roughly fourfold to fivefold over the constant-witness static baseline, confirming that proprioceptive supervision transfers to articulated geometry. Low button errors do not establish visual localization or lock awareness because both buttons occupy fixed sites. The main offline failure mode is lock-state asymmetry on the window, where median error rises sharply when locked (41.9~mm) compared with unlocked (8.9~mm), whereas drawer error changes little. Because both axes start unlocked in \texttt{open} and both handle medians passed the 25~mm gate, we ran a 30-world paired closed-loop probe of Exact $k$-NN (Soft Warp) with prescribed operation order and tool yaw (750 plus 50 steps). All 30 trials completed in both arms. Oracle anchors solved 16/30 (53.3\%) episodes on Ever, Primary, and Released (16/30 drawer and 30/30 window), while visual RGB anchors solved 8/30 Ever and 7/30 (23.3\%) Primary and Released (8/30 drawer and 27/30 window). Visual predictions stayed accurate for the window (6.6~mm start and 12.7~mm end median error) and drawer engagement (8.5~mm), but degraded to 33.6~mm at the drawer destination. This shortened the median requested drawer stroke from 160.0~mm to 120.1~mm, leaving the drawer displaced by less than 20~mm in 18/30 visual trials versus 7/30 oracle trials. Closed-loop handle-motion feedback, lock-state inference, and autonomous interaction ordering therefore remain open beyond this study.

\begin{table}[t]
\centering
\caption{Zero-Retry Frozen Replication on Procedural Bank~A (750 Single-Worker and 750 Two-Worker Soft Play First Attempts)}
\label{tab:zero_retry}
{%
\small
\setlength{\tabcolsep}{5pt}
\begin{tabular}{lccccc}
\toprule
\textbf{Frozen Method} & \textbf{Completed} & \textbf{Primary} & \textbf{Operational} & \textbf{$\Delta$ vs.} & \textbf{Holm $p$} \\
 & & & \textbf{Released} & \textbf{Anchor} & \\
\midrule
\multicolumn{6}{l}{\textit{Fixed-Phase 16-Waypoint Interface (Neural Tracker, Single-Worker)}} \\
Fixed-Phase Flow (Anchor) & 150 / 150 & 82.0\% (123) & 84.7\% (127/150) & -- & -- \\
Visual-Only Completion & 150 / 150 & 86.0\% (129) & 89.3\% (134/150) & $+4.7$ pp & 0.0327 \\
0-Intervention RCD Selector & 150 / 150 & 74.0\% (111) & 75.3\% (113/150) & $-9.3$ pp & 0.0020 \\
Isolated Contact Readout & 150 / 150 & 60.7\% (91) & 62.0\% (93/150) & $-22.7$ pp & 0.00018 \\
Flat Transformer (10.2M) & 145 / 150 & 18.7\% (28) & 37.3\% (56/150) & $-47.3$ pp & 0.00004 \\
\midrule
\multicolumn{6}{l}{\textit{Soft Play Interface (Exact $k$-NN, 12/3--12 Proportional Tracker)}} \\
Soft Play (Anchor) & 150/150 & 81.3\% (122) & 84.0\% (126/150) & -- & -- \\
2D Visual-Only Stopping & 150/150 & 88.0\% (132) & 90.0\% (135/150) & +6.0 pp & 0.140 \\
0-Intervention RCD Selector & 150/150 & 78.7\% (118) & 82.0\% (123/150) & $-2.0$ pp & 0.756 \\
Isolated Contact Readout & 150/150 & 70.0\% (105) & 71.3\% (107/150) & $-12.7$ pp & 0.100 \\
Unweighted Readout (No Eq.~\ref{eq:proj_residual}) & 150/150 & 72.0\% (108) & 80.0\% (120/150) & $-4.0$ pp & 0.756 \\
\bottomrule
\end{tabular}%
}
\end{table}

\section{Reproducibility Audit and Operational Accounting}\label{app:zero_retry} 


Because our initial Bank~A run experienced 29 pre-command infrastructure startup faults across 28 configurations (retried once without inspecting outcomes), we ran a locked, zero-retry Bank~A replication across five fixed-phase arms (750 single-worker first attempts) and five Soft Play arms (750 two-worker first attempts with serialized initialization, Table~\ref{tab:zero_retry}). In the fixed-phase block, five faults occurred in one Flat Transformer batch (four startup failures and one mid-episode crash) and are scored as zero in the 150-trial denominator (37.3\% operational versus 38.6\% completed-only). Neither Fixed-Phase Flow nor the passive RCD selector failed, and all 750 Soft Play trials completed with bitwise-exact initial states and supplied goals.

Across all 24,510 subsequent scored first-attempt trials (7,950 Bank~B and Native evaluations, 5,100 temporal-shift and sensor-robustness trials, 2,100 tracker and 2D-object controls, and 9,360 contact-aligned play-path and Scene trials including the 1,500 follow-up start-only and raw-decoded runs), we ran with zero rollout retries and zero simulator planning calls. Only seven pre-command startup faults occurred (all in Native Triple extensions) and are scored as zero in every operational denominator. Initial physics states and supplied canonical goals matched bitwise across the paired play-path and Scene suites, as did all Cube raw renders. Minor GPU rendering drift appeared in a subset of raw Scene RGB images (within our locked 0.05 MAE tolerance), and restricting Table~\ref{tab:scene_motion} to the 98 episodes strictly bitwise-identical across all 12 arms preserves the exact ranking (soft, raw, and start-only Released counts of 78, 77, and 58 for Endpoint Flow and 80, 27, and 3 for ExtraTrees, plus soft and start-only counts of 60 and 3 for exact $k$-NN and 72 and 1 for e-means). Likewise, the 29 bitwise-identical \texttt{open} pairs yield 15 oracle and 7 visual successes.



\end{document}